\documentclass[11pt,letterpaper]{article}
\usepackage[T1]{fontenc}
\usepackage[margin=1in]{geometry}
\usepackage{amsmath,amssymb,amsthm,mathtools}
\usepackage{newtxtext,newtxmath}
\usepackage{microtype,booktabs,graphicx,needspace}
\usepackage[font=small,labelfont=bf,labelsep=period]{caption}
\usepackage[round,authoryear]{natbib}
\usepackage{xcolor}
\definecolor{linkblue}{RGB}{22,63,100}
\usepackage[colorlinks=true,allcolors=linkblue,hyperfootnotes=false]{hyperref}
\hypersetup{
  pdftitle={When Does Looping Help? Adaptive Depth and Risk Reversal in Neural Networks},
  pdfauthor={Xinyu Tian and Xiaotong Shen}
}
\allowdisplaybreaks[1]

\newtheorem{pwtheorem}{Theorem}[section]
\newtheorem{pwlemma}[pwtheorem]{Lemma}
\newtheorem{pwproposition}[pwtheorem]{Proposition}
\newtheorem{pwcorollary}[pwtheorem]{Corollary}
\theoremstyle{remark}\newtheorem{pwremark}[pwtheorem]{Remark}
\newcommand{\pwE}{\mathbb E}\newcommand{\pwProb}{\mathbb P}
\newcommand{\pwU}{\mathcal U}\newcommand{\pwLL}{\mathcal L}\newcommand{\pwG}{\mathcal G}
\newcommand{\pwrelu}{\operatorname{ReLU}}\newcommand{\pwclip}{\operatorname{clip}}
\newcommand{\pwPn}{\mathbb P_n}\newcommand{\pwnorm}[1]{\left\lVert #1\right\rVert}
\newcommand{\pwAff}{\mathcal A}

\title{\vspace*{-2em}\bfseries When Does Looping Help?\\[3pt]
  \Large Adaptive Depth and Risk Reversal in Neural Networks}
\author{Xinyu Tian \qquad Xiaotong Shen\\[5pt]
  \normalsize School of Statistics, University of Minnesota, Minneapolis, MN 55455, USA\\[2pt]
  \small\href{mailto:tianx@umn.edu}{\texttt{tianx@umn.edu}}\qquad
  \href{mailto:xshen@umn.edu}{\texttt{xshen@umn.edu}}}
\date{\vspace{-0.7em}}

\begin{document}
\maketitle
\begin{abstract}
Looping can reduce worst-case prediction risk at the expense of making
noise easier to fit. We quantify this tradeoff for looped and untied
residual ReLU networks trained by least squares under Gaussian
regression. Subject to a shared budget on distinct parameters---and
given sufficient width and precision---a loop of appropriate depth
achieves the minimax rate over a H\"older ball of smoothness greater
than one. Yet at this depth, every near-minimizer of the training
objective suffers risk of the same order even when the true target is
affine. For an affine trend perturbed by a fixed-shape smooth
interaction, the minimax risk governs a sharp regime reversal: the
looped network outperforms its untied counterpart when the squared
interaction strength lies well above this threshold, whereas the untied
network wins when it lies well below. Across a range of weak
interactions, choosing the loop depth via independent validation
recovers the looped architecture's advantage without sacrificing minimax
optimality.
\end{abstract}

\section{Introduction}

A looped network gains depth by applying the
same trainable block repeatedly
\citep{dehghani2019,lan2020}. An untied network
fits a separate block at each stage. Under a fixed
cap on distinct coefficients, weight sharing lets a
network perform more computation and approximate
finer features of a function \citep{zhang2023,liang2026}.
This flexibility can reduce worst-case prediction
risk~\mbox{\citep{tian2026}}.

Additional depth can hurt prediction on weak
signals. Consider an affine trend plus a smooth
interaction. As the interaction weakens, the gain
from approximating it more accurately shrinks.
A deep loop can still reduce training loss by
fitting local fluctuations in the noise.

\textbf{The cost of fitting noise.} We study this effect in Gaussian regression with
residual ReLU networks. At an affine target, a
loop of depth $T$ fitted by least squares has risk of
order $(T+\log n)/n$, compared with $(\log n)/n$
for the untied fit, under the width and depth
conditions of Theorem~\ref{pw:thm:main}. To prove the lower
bound, we construct a loop that fits the signs of
local noise fluctuations. We then show that every
near-minimizer must incur the corresponding
prediction error (Proposition~\ref{thm:transfermain}).

\textbf{Risk reversal.} For smooth nonaffine targets, the approximation
advantage of looping can dominate this cost.
With sufficient width and precision, balancing
approximation and noise fitting yields the minimax
rate over a H\"older ball of smoothness greater than
one (Theorem~\ref{thm:smooth-risk}). At this depth the loop's
risk at each fixed nonaffine target in the ball is
asymptotically negligible relative to that of any
untied estimator under the cap
(Corollary~\ref{pw:cor:dichotomy}). For an interaction of fixed shape
and decreasing amplitude, the ranking changes
when its squared amplitude is comparable to the
minimax risk (Theorem~\ref{thm:local-crossover}).

\begin{figure}[htbp]
\centering
\includegraphics[width=\textwidth]{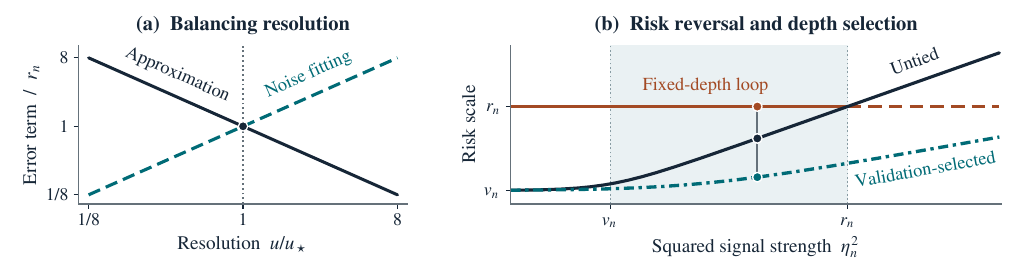}
\caption{Two risk reversals under a common coefficient cap. Schematic rates on log scales for $d=4$ and $s=2$.
(a) Approximation and noise fitting balance at resolution $u_\star=\sqrt n$, giving risk of order $r_n=n^{-1/2}$.
(b) Loop and Untied exchange ranks at $\eta_n^2\asymp r_n$.
For the fixed-depth loop, $r_n$ gives the risk order for weak signals (solid) and an upper bound for stronger signals (dashed).
Dots mark one signal in the shaded range $v_n=\log(en)/n\ll\eta_n^2\ll r_n$.
The lowest curve bounds Adaptive Loop risk from above.}
\label{fig:resource}
\end{figure}

\textbf{Adaptive depth.} An interaction can be strong enough to estimate
but too weak to justify the depth needed for the
hardest targets. This occurs when its squared
amplitude is large relative to $(\log n)/n$ yet small
relative to the minimax risk (Figure~\ref{fig:resource}).
For full loop least squares, any prespecified depth
up to the balancing depth that attains the minimax
rate incurs higher risk than Untied on these signals.
Validation over a geometric grid of depths preserves
the minimax rate and improves on the untied fit
(Theorem~\ref{thm:selection}).

Previous work on approximation
\citep{barron1993,yarotsky2018,siegel2023,xu2025} and recurrent
computation \citep{giannou23,yang2024,gatmiry2024}
describes what networks can represent or compute.
Our comparison turns on which functions least
squares selects. We relate the capacity of recurrent networks
\citep{koiran98} and the precision of their weights
\citep{ou2024quant} to the prediction risk of empirical minimizers \citep{birge1993,chatt14,kur2020}.

\citet{tian2026} establish a worst-case advantage of looping
under a common parameter budget. We characterize when this
advantage reverses and how adaptive depth restores it.
Our multiscale construction also removes the logarithmic
overhead in approximation depth while allowing finite precision.

Under a common budget of weight bits, untied
networks can trade precision for layers. At the minimax resolution,
the families then have matching risk orders at
affine targets and in the worst case, with state
precision charged separately and computation
unrestricted (Proposition~\ref{prop:equalbits}).

The paper is organized as follows.
Section~\ref{pw:sec:setup} defines the models and budgets.
Sections~\ref{sec:noise} and~\ref{pw:sec:mainresults} quantify the cost of fitting
noise and locate the risk reversal. Section~\ref{sec:adaptive}
studies adaptive depth. Sections~\ref{sec:experiments} and~\ref{sec:discussion}
present numerical illustrations and discuss open
questions.

\section{Setting and Resources}\label{pw:sec:setup}
We observe $n$ independent pairs with
\[
 \begin{gathered}
 X_i\sim\operatorname{Unif}([0,1]^d),\qquad Y_i=f(X_i)+\varepsilon_i,\\
 \varepsilon_i\mid X_i\sim N(0,\sigma^2),
 \end{gathered}
\]
where $\sigma,H>0$ are fixed. Targets and predictions
take values in $[-H,H]$. Write $\pwAff$ for the affine
functions.

For $s>0$, write $s=k+\beta$ with integer $k\ge0$
and $0<\beta\le1$. In the H\"older ball $\mathcal H_d^s(H)$,
all derivatives through order $k$ are continuous and
bounded by $H$, and those of order $k$ have
$\beta$-H\"older seminorm at most $H$. For the
nonaffine comparison we take $s>1$ to ensure
continuous differentiability.
{The classical minimax rate for squared error is
$r_n=n^{-2s/(2s+d)}$ \citep{stone1982,schmidt2020}.
For $s=2$ and $d=4$, the reversal occurs on the scale
$n^{-1/2}$ in squared signal strength, or $n^{-1/4}$
in amplitude.}

\paragraph{A common coefficient budget.}
Both networks map the $d$ inputs to $q$ coordinates
by an affine encoder. Each residual block updates these
coordinates through a hidden layer of width $r$.
For $z\in\mathbb R^q$ the update is
\begin{equation}\label{eq:block}
 \Phi_\theta(z)=z+W_2\pwrelu(W_1z+b_1)+b_2.
\end{equation}
A loop in $\pwG_L(q,r,T)$ applies the same block
$T$ times. Its affine output is clipped to $[-H,H]$, giving
\[
 x\mapsto\pwclip_H\{w^\top\Phi_\theta^{\circ T}(Ex+e)+w_0\}.
\]
An untied network in $\pwG_U(q,r,t)$ uses $t$ blocks
with separate weights. All coefficients lie in $[-M,M]$.
Counting every dense slot, including zeros and fixed
constants, gives
\begin{align}
 D_L(q,r)&=(2q+1)r+q(d+3)+1,\\
 D_U(q,r,t)&=q(d+2)+1+t\{(2q+1)r+q\}.
\end{align}
Fix a budget $B$, widths $q,r$ with $D_L(q,r)\le B$,
and a deterministic loop depth $T_n$. We compare
\begin{equation}\label{pw:eq:classes}
 \pwLL_n=\pwG_L(q,r,T_n),\qquad
 \pwU_B=\bigcup_{D_U(q',r',t)\le B}\pwG_U(q',r',t).
\end{equation}
The untied fit may select any admissible integer widths
and depth from the data. Each extra block counts
against $B$, so untied depth is bounded. Loop depth
can grow with $n$ at fixed widths.
Section~\ref{pw:sec:bitsmain} introduces finite precision.

\paragraph{Full least squares.}
Write $L_n(g)=\mathbb P_n(Y-g)^2$ for training loss,
where $\mathbb P_n$ denotes the sample average.
A \emph{full fit} in either class $\mathcal G$ is any
measurable $\widehat g\in\mathcal G$ satisfying
\begin{equation}\label{pw:eq:mle}
 L_n(\widehat g)\le\inf_{g\in\mathcal G}L_n(g)+\kappa/n
\end{equation}
for fixed $\kappa\ge0$. This includes every measurable
choice of an exact minimizer. In this Gaussian model
the same fits maximize likelihood up to a constant
tolerance.
Write $\widehat g_L$ and $\widehat g_U$ for the loop and untied fits.

\paragraph{Prediction risk.}
For a fresh input, the squared prediction error of $g$
is $Q_f(g)=\|g-f\|_2^2$, integrated over the input law.
Averaging over training samples gives the excess
prediction risk $\mathbb E_f Q_f(\widehat g)$.
We state rates using the equivalent squared Hellinger
risk $R_n(f;\widehat g)=\mathbb E_f h^2(P_f,P_{\widehat g})$,
where $P_f$ is the law of one observation. Gaussian
integration gives
\begin{equation}\label{pw:eq:hell}
 h^2(P_f,P_g)=2\mathbb E_X\!\left[1-e^{-(f(X)-g(X))^2/(8\sigma^2)}\right].
\end{equation}
Since both functions are bounded, for some $c_{H,\sigma}>0$,
\begin{equation}\label{pw:eq:metric}
 c_{H,\sigma}Q_f(g)\le h^2(P_f,P_g)\le Q_f(g)/(4\sigma^2).
\end{equation}
The two risks thus have identical rates, and a risk
ratio tends to zero or infinity under one loss exactly
when it does under the other. Write $R_L$ and $R_U$
for the Hellinger risks of full looped and untied fits.
We write $a\lesssim b$ if $a\le Cb$ for a fixed $C>0$
and $a\asymp b$ if $a\lesssim b$ and $b\lesssim a$.
Subscripts indicate allowed dependence.

\section{The Cost of Fitting Noise}\label{sec:noise}
\subsection{Affine targets}\label{sec:affine}
With exact arithmetic, both classes can reproduce
the affine signal. Any reduction in training loss
relative to the truth comes from fitting noise.
\begin{pwtheorem}[Matching affine risks]\label{pw:thm:main}
Fix $s>0$. Assume $q\ge d+5$, $r\ge17$, $M\ge\max\{2,H\}$ and $B\ge D_L(q,r)$. Let $T_n$ be deterministic positive integers with
\begin{equation}\label{pw:eq:schedule}
 T_n\log(en)=o(n).
\end{equation}
At each fixed affine $f\in\mathcal H_d^s(H)$, all full fits obey
\begin{equation}\label{pw:eq:affineboundary}
 R_U(f)\asymp_f\frac{\log(en)}n,\qquad
 R_L(f)\asymp_f\frac{T_n+\log(en)}n.
\end{equation}
The same rates hold for expected squared prediction
error. Both lower bounds on squared prediction error
hold with probability tending to one. Constants may
depend on the fixed resources and $f$, but are uniform
in $n$ and $T_n$.
\end{pwtheorem}

Even on a straight line, the loop pays for depth
through the term $T_n/n$. Its risk relative to the untied
fit diverges when $T_n$ grows faster than $\log n$.

\subsection{From training gain to population risk}\label{sec:mechanism}
We construct a loop that fits local noise, then
bound the training gain of every predictor with
small population error.

\paragraph{Step 1. Independent local choices.}
At depth $T\ge8$, reserve $\lceil\log_2 T\rceil$ steps
for rescaling. Each of the remaining $K$ steps reads
one sign for a triangular bump, or tent.
Divide an interval on one input coordinate into $K$
equal cells. In each cell place a tent $\phi_j$ of height
$1/2$ that vanishes at the endpoints. On an interval
where the target allows small perturbations of either
sign, the loop can realize
\begin{equation}\label{eq:signfamily}
 g_\omega(x)=f(x)+A\sum_{j=1}^K\omega_j\phi_j(x),
 \qquad \omega\in\{-1,1\}^K.
\end{equation}
The encoder stores one sign separately and the rest in
a single base-four bias. Each step reads one sign and
adds its tent. This uses the same block of widths $d+5$
and $17$ at every step (Lemma~\ref{pw:lem:bank}).
For a constant target at the clipping boundary, each
step can either add an inward tent or skip it.

\paragraph{Step 2. A gain proportional to depth.}
For $v=g-f$, the gain over the truth is
\[
 I_n(v)=L_n(f)-L_n(g)=2\mathbb P_n(\varepsilon v)-\mathbb P_n v^2.
\]
Choose each sign to agree with the noise correlation
on its cell. Given the inputs, the correlations are
independent Gaussians because the tents have disjoint
interiors. Their absolute values add, while the squared
cost is unchanged by the signs.

For $T=T_n\to\infty$, condition~\eqref{pw:eq:schedule}
ensures the sum of squared tent values in every cell
is of order $n/K$ with high probability. Each noise
correlation sum then has
standard deviation of order $\sigma\sqrt{n/K}$.
Taking $A$ a small constant times $\sigma\sqrt{K/n}$
yields a gain of order $\sigma^2 K/n$ with high
probability. The same order holds for inward tents
(Lemma~\ref{pw:lem:largegain}).

\paragraph{Step 3. A uniform lower bound.}
A full fit must match the tents' gain up to $\kappa/n$.
The key is to compare that gain with the size of a
cover of the fitted class (Proposition~\ref{thm:transfermain}).

Let $\log(en)\le\rho_n=o(n)$. Suppose the class admits
a uniform $n^{-4}/2$-cover of size at most $e^{C_0\rho_n}$
and achieves gain at least $\gamma\rho_n/n$ for some
fixed $\gamma>0$ with high probability. For fixed
$v=g-f$ and $\lambda>\sigma^{-2}$, Gaussian
integration gives
\begin{equation}\label{eq:mainmgf}
 \mathbb E e^{\lambda nI_n(v)}
 =\left[\mathbb E_X e^{(2\sigma^2\lambda^2-\lambda)v(X)^2}\right]^n.
\end{equation}
Since $|v|\le2H$, convexity bounds the right side by
$\exp\{nJ_\lambda\|v\|_2^2\}$ for some $0<J_\lambda<\infty$.
Take one class member from each occupied cover ball.
Markov's inequality and a union bound give, simultaneously
for all representatives and with probability at least
$1-e^{-\rho_n}$,
\[
 \lambda I_n(v)\le J_\lambda\|v\|_2^2+
 (C_0+1)\rho_n/n .
\]
Passing to the full class costs $o_{\pwProb}(\rho_n/n)$.
Every full fit gains at least $\gamma\rho_n/n-\kappa/n$
on the gain event. Choosing $\lambda\gamma>C_0+2$
therefore gives squared error at least $c\rho_n/n$
with high probability.
\paragraph{Completing the comparison.}
For the loop, sensitivity to the shared parameters
grows at most exponentially in depth
(Lemma~\ref{pw:lem:sensitivity}). We can therefore
take $\rho_n=T_n+\log(en)$. The tents supply the
required gain when $T_n\ge\log(en)$.
For shorter loops and the untied class, a single tent
can move among order $n^{1/4}$ disjoint locations.
The maximum of the independent squared Gaussian
scores gives a gain of order $(\log n)/n$
(Lemma~\ref{pw:lem:loggain}). The same covers yield
matching upper bounds by Lemma~\ref{pw:lem:upper}.

\citet{fukumizu2003} showed that with at least two redundant
hidden units, the log-likelihood gain can exceed $c\log n$
with probability bounded away from zero. Here we turn
training gains into risk lower bounds for all near-minimizers.
\subsection{Coefficient and state precision}\label{pw:sec:bitsmain}
Depth affects ReLU approximation and capacity
\citep{yarotsky2018,bartlett2019}. Weight precision
affects approximation and covering numbers
\citep{ou2024quant,ou2026covering}.
With $b_n$ fractional bits per coefficient, the grid
spacing is $2^{-b_n}$. For exact states this replaces
$T_n$ by $\min(T_n,b_n)$ in the affine risk under the
conditions of Theorem~\ref{thm:precisionlaw}.

With $p_n$ fractional bits per state coordinate,
$Q_{p_n}$ clips to $[-2,2]$ and rounds down to a
multiple of $2^{-p_n}$. We apply it to the input, the
encoded state and each updated state. The block and
readout act exactly on their stored inputs.
\begin{pwtheorem}[Finite state precision]\label{thm:state}
Use the full grids with $q\ge d+7$, $r\ge22$,
$M\ge\max\{2,H\}$ and $B\ge D_L(q,r)$. Define the
effective resolution $u_n=\min(T_n,b_n,p_n)$.
Assume $u_n\log(en)=o(n)$ and
$\min(b_n,p_n)\ge4\lceil\log_2(en)\rceil+C_0$
for a sufficiently large constant $C_0$.
At each fixed affine $f\in\mathcal H_d^s(H)$, all
full fits obey
\begin{equation}\label{eq:intro-precision-v10}
 R_U(f)\asymp_f\frac{\log(en)}n,\qquad
 R_L(f)\asymp_f\frac{u_n+\log(en)}n.
\end{equation}
\end{pwtheorem}

\paragraph{The two roles of state precision.}
Once depth exceeds the smaller of the two bit
counts, further steps leave the affine risk order
unchanged. A rounded block reuses one transition table on
$\exp(O(p_n))$ states. Quadratic threshold tests in
a fixed number of coefficients determine all entries.
Counting their joint sign patterns bounds the log
number of tables by $O(p_n)$, independent of depth.
For the lower bound a shared block reads order $u_n$
signs when $u_n\ge\log(en)$ and holds its output fixed
after decoding (Appendix~\ref{app:state}).

Rounding also hides variation inside each input cell.
For a nonconstant affine target this adds a term of
order $2^{-2p_n}$ to both rates if we drop the lower
bound on state precision (Corollary~\ref{cor:coarse}).

\subsection{Prediction error at a given training gain}\label{sec:gain-rule}
We can measure training gain without knowing the
truth or the minimum loss over the network class.
Let $\widehat a$ be the least squares affine fit under
the coefficient and output bounds
(Appendix~\ref{app:candidate-fitting}) and set
$G_n(g)=L_n(\widehat a)-L_n(g)$.

We now omit sample size subscripts on depth,
precision and resolution. On grids, $u$ is the minimum
of depth and the available precisions, counting state
precision only when states are rounded.
\begin{pwtheorem}[Asymptotic cost of training gain]\label{thm:gainrule}
Assume the conditions of Theorem~\ref{pw:thm:main}
for real weights, \ref{thm:precisionlaw} for rounded weights
alone or \ref{thm:state} for rounded weights and states.
Fix an admissible affine $f$ with $\|f\|_\infty<H$.
For exact arithmetic take $K=T-\lceil\log_2T\rceil$.
On grids take the largest power of two $K\le u/2$.
Suppose $K/\log(en)\to\infty$.

For any fixed $c>0$, with probability tending to one every loop
predictor $g$ in the class satisfies
\[
 G_n(g)\ge c\sigma^2K/n
 \quad\Longrightarrow\quad
 c_1K/n\le Q_f(g)\le c_2K/n
\]
with $c_1,c_2>0$ allowed to depend on $c$ and the fixed
model parameters. The same bounds hold for
$\|g-\Pi g\|_2^2$, where $\Pi$ projects onto affine functions.
An explicit fit attains the threshold
with probability tending to one for each $0<c<2/\pi$. Selecting by training loss between this fit
and any proposed loop has expected risk of order $K/n$.
\end{pwtheorem}

Above the gain threshold, the nonlinear component
alone captures the order of the prediction error.
Indeed, at any affine truth,
\[
 Q_f(g)=\|g-\Pi g\|_2^2+\|\Pi g-f\|_2^2.
\]

\paragraph{An explicit training rule.}
Choose tent signs by their correlations with the affine
residuals and fit one common amplitude by least squares.
In units of $\sigma^2K/n$, both the gain and squared
prediction error converge in probability to $2/\pi$.
Halving the amplitude retains three quarters of the gain
at one quarter of the leading prediction cost
(Appendix~\ref{app:gainproof}).

\needspace{9\baselineskip}
\section{Risk Reversal on Smooth Targets}\label{pw:sec:mainresults}
On smooth targets, finer approximation can offset
the cost of fitting noise.

\subsection{Minimax and least squares risk for loops}
Fix $d$, $H>0$ and $s>1$. The effective resolution
is $u=T$ in exact arithmetic and $u=\min(T,b,p)$
with rounded weights and states. Write $\mathcal R^*$
for the minimax risk over $\mathcal H_d^s(H)$ among
measurable estimators taking values in the loop
class. Set $a=2s/d$.
\begin{pwtheorem}[Smooth risk under a fixed budget]\label{thm:smooth-risk}
For sufficiently large fixed $q,r,M$ depending only on
$d,s,H$, with $B\ge D_L(q,r)$, $n\ge2$ and $u\ge1$,
\[
\mathcal R^*\asymp u^{-a}+r_n,\qquad r_n=n^{-2s/(2s+d)}.
\]
If $u=o(n)$, every full loop fit satisfies
\begin{equation}\label{pw:eq:rn}
 \sup_{f\in\mathcal H_d^s(H)}R_L(f)
\asymp u^{-a}+\frac{u+\log(en)}n .
\end{equation}
\end{pwtheorem}

Balancing the approximation error $u^{-a}$ against
the noise cost $u/n$ gives
\begin{equation}\label{pw:eq:originalT}
 u\asymp u_\star:=n^{d/(2s+d)},\qquad u_\star/n=r_n.
\end{equation}
At this resolution, full least squares attains the
minimax rate (Figure~\ref{fig:resource}(a)). A deeper loop
can still implement a coarser approximation. Full
least squares continues to fit noise even at $f=0$,
and its worst-case risk exceeds the minimax rate by a
factor of order $u/u_\star$ if $u/u_\star\to\infty$ and $u=o(n)$.

\begin{proof}[Proof sketch]
\leavevmode\\*
\textbf{Multiscale construction.}
On a dyadic grid with $m=2^{Jd}$ finest cells, project
the target onto polynomials of degree at most $\lceil s\rceil-1$
on each cube. Store the root projection and each child's
correction to its parent in the child's coordinates.
Summing along a path recovers the finest projection.
Smoothness bounds each level-$j$ correction coefficient
by $O(2^{-js})$. Rounding on a mesh of size
$2^{-\lceil Js\rceil-J+j}$ costs $O(1+J-j)$ bits per cell
and keeps the total rounding error along a path within
$O(2^{-Js})$. The finest levels have the most cells
but need the fewest bits per cell, giving $O(m)$ bits
in total. A fixed-width loop scans each level once,
achieving squared approximation error $O(m^{-2s/d})$
in $O(m)$ steps with $O(m)$ fractional bits per weight
and state coordinate (Lemma~\ref{lem:multicode}).

\needspace{5\baselineskip}
\textbf{Upper bounds.} Estimate the projection coefficients
by empirical moments and clip the corrections to their
known ranges before rounding. Each level-$j$ cube has
probability $2^{-jd}$, so the variance of each moment
estimate is $O(2^{jd}/n)$. For $m\le c u$, summing the
root mean squared errors over levels gives
\[
 \pwE Q_f(\widehat g_m)\le C\{m^{-2s/d}+m/n\}.
\]
Taking $m\asymp\min(u,u_\star)$ gives the minimax
upper bound. For full least squares, combine the
approximation at $m\asymp u$ with the log covering
number $O(u+\log n)$ in Lemma~\ref{pw:lem:upper}
to obtain the upper bound in~\eqref{pw:eq:rn}.

\textbf{Lower bounds.} Vary the signs of smooth bumps
of height $m^{-s/d}$ on $m$ disjoint cubes. At
$m\asymp u_\star$, the probability of misclassifying
each sign stays bounded away from zero under a uniform
prior, giving the sampling term $r_n$. For $m$ a large
enough multiple of $u$, the packing exceeds the loop's
covering number, giving the approximation term $u^{-a}$.
Finally, for $u_\star\le u=o(n)$, choosing the signs
of disjoint tents to match their noise correlations
at zero yields training gain of order $u/n$.
Proposition~\ref{thm:transfermain} converts this gain
into the matching risk lower bound. See
Appendix~\ref{app:generalfit} for the full proof.
\end{proof}

\subsection{Reversal at fixed targets}
At balance the loop's worst-case risk is of order
$r_n$. The untied fit does better at affine targets
but incurs a fixed approximation error at any smooth
nonaffine target. Under exact arithmetic the untied
class is compact, and each member is piecewise affine
with finitely many pieces. A continuous gradient taking
only finitely many values must be constant. Hence
\begin{equation}\label{pw:eq:gap}
 \inf_{g\in\pwU_B}h^2(P_f,P_g)>0
 \quad\text{for smooth nonaffine } f .
\end{equation}
The same argument applies with state saturation.
Rounding down changes untied predictions by $O_B(2^{-p})$
uniformly (Appendix~\ref{pw:sec:geometry}).
Write $\mathcal U_n$ for the untied class under the chosen
arithmetic and the common coefficient cap.
Recall that $\pwAff$ denotes the class of affine functions.

\needspace{8\baselineskip}
\begin{pwcorollary}[Risk reversal at fixed targets]\label{pw:cor:dichotomy}
Under Theorem~\ref{thm:smooth-risk} with $u\asymp u_\star$,
use the same arithmetic for both full fits. Then
\begin{equation}\label{pw:eq:dichotomy}
 \frac{R_L(f)}{R_U(f)}\longrightarrow
 \begin{cases}
 0,&f\in\mathcal H_d^s(H)\setminus\pwAff,\\
 +\infty,&f\in\mathcal H_d^s(H)\cap\pwAff.
 \end{cases}
\end{equation}
In the second case the ratio has order $u/\log(en)$.
\end{pwcorollary}

The first limit is pointwise. A fixed nonaffine
function has a positive approximation error under
the untied cap, but that error can be arbitrarily
small near an affine function.

\needspace{9\baselineskip}
\subsection{The scale of local risk reversal}
At the balancing resolution, we let the target
approach an affine function. Along a fixed nonaffine
direction, the minimax risk sets the reversal scale.
\begin{pwtheorem}[Local risk ratios]\label{thm:local-crossover}
Under Corollary~\ref{pw:cor:dichotomy}, fix
$0<c_-\le u/u_\star\le c_+<\infty$ and an affine
$f_\star$ in the ball. For $f_n$ in the ball let
$\delta_n=\|f_n-f_\star\|_2$. There is a constant
$c>0$ such that uniformly for $\delta_n^2\le c r_n$,
\[
 \frac{R_U(f_n)}{R_L(f_n)}
 \lesssim \frac{\delta_n^2+\log(en)/n}{r_n}.
\]
If $f_n=f_\star+\eta_n\varphi$ lies in the ball for a fixed nonaffine
$\varphi$ of finite H\"older norm of order $s$ and
$\|\varphi\|_2=1$, then for $\eta_n^2\ge r_n$ and
every estimator $\widehat f_{U,n}$ valued in $\mathcal U_n$,
\[
 \frac{R_L(f_n)}{R_n(f_n;\widehat f_{U,n})}
 \lesssim_\varphi \frac{r_n}{\eta_n^2}.
\]
\end{pwtheorem}

Along a fixed direction, the bounds place the reversal
between two constant multiples of $r_n$ in squared signal
strength (Figure~\ref{fig:resource}(b)). The upper threshold
depends on $\varphi$. Even after centering and rescaling,
untied networks have a bounded number of affine pieces
per line before flooring (Appendix~\ref{pw:sec:geometry}).
Proposition~\ref{prop:hinge} shows that a varying
direction can preserve the untied advantage.

\begin{pwremark}[Role of smoothness]
{Only the reverse comparison requires $s>1$.
For $0<s\le1$, cell averages give error $O(2^{-js})$
in Theorem~\ref{thm:smooth-risk}, and the near-affine bound
still holds. But the ball then contains small multiples
of $(x_1-1/2)_+$, which one untied ReLU represents
exactly in real arithmetic.}
\end{pwremark}

\subsection{The role of the storage budget}\label{sec:storage}
The preceding separation uses a fixed number of
coefficients. If we fix the total number of weight bits
instead, untied networks can store more layers by
using fewer bits per coefficient.
\begin{pwproposition}[Trading precision for depth]\label{prop:equalbits}
Under Theorem~\ref{thm:smooth-risk} in the rounded model,
give each class $S\asymp u_\star$ weight bits and state
precision $p\ge S$ charged separately. The loop uses
$b=\lfloor S/D_L\rfloor-w$ fractional bits with $w$ sign
and integer bits, and $T\ge S$. Let $\mathcal V_S$ contain all untied shapes
and common word lengths within $S$ bits. With execution
uncharged, both full fits have risk of order $S/n$ at
every fixed affine target in the ball and in the worst
case over the ball.
\end{pwproposition}
With order $S$ layers, the untied class can both
implement the multiscale approximation and fit order
$S$ noise signs (Appendix~\ref{app:generalfit}).

\paragraph{Trading precision for width.}
A loop can also use short words. At fixed precision,
widths of order $\sqrt N$ provide order $N$ weight
bits. State precision then controls how much of
this storage can be used to fit noise.
\begin{pwtheorem}[Fixed weight precision]\label{thm:words}
Fix $s>1$. Let $N\to\infty$, $N=o(n)$, and fix sufficiently large
$M,b,C_1,C_2$ depending on $d,s,H$. Take
$q=r=\lceil C_1\sqrt N\rceil$ and deterministic $T\ge C_2N$.
All coefficients, including the encoder and readout,
range over $2^{-b}\mathbb Z\cap[-M,M]$. For integer
$p\ge0$, round the state after encoding and after each
block. Inputs may be exact or rounded to the same grid.
The minimax risk and the risk of
any full loop fit on $\mathcal H_d^s(H)$ satisfy
\begin{equation}\label{eq:coarsewords}
\begin{aligned}
 \mathcal R^*&\asymp r_n+N^{-a}+2^{-2p},\\
 \sup_f R_L(f)&\asymp N^{-a}+2^{-2p}
              +\frac{\min\{N,2^{dp}\}}n .
\end{aligned}
\end{equation}
If $N\ge u_\star$ and $p\ge C_2\log N$, then
$R_L(0)\asymp N/n$.
\end{pwtheorem}

\begingroup
For rounded inputs, the terms $2^{-2p}$ and $2^{dp}$
reflect variation within a cell and the number of
cells. With exact inputs the fixed weight grid splits
each cell into only a bounded number of pieces.
At $N\asymp u_\star$ both risks have order $r_n$
precisely when $p\ge s\log_2(n)/(2s+d)-O(1)$.
Appendix~\ref{app:finite-family} gives the proof and execution costs.
\endgroup

\needspace{6\baselineskip}
\section{Risk Reversal under Adaptive Loop Depth}\label{sec:adaptive}

At the balancing depth $T$, Loop pays for fitting
noise even when the interaction is weak. We now let
the data choose how many times to apply the block,
keeping the coefficient cap fixed.

Split the sample at random into $m$ training and $k$
validation observations, with $m,k\asymp n$. All fits use
the same training sample and satisfy~\eqref{pw:eq:mle}
with sample size $m$.
\begin{itemize}
\item \textbf{Loop} fits a single loop at depth $T$.
\item \textbf{Untied} minimizes training loss over the
union of admissible untied architectures.
\item \textbf{Adaptive Loop} fits a separate loop at each
depth $t\in\mathcal T$ and selects the one with the lowest
mean squared validation loss. Ties favor smaller
depths.
\end{itemize}
Write $R_L$, $R_U$ and $R_{\rm AL}$ for their respective
risks. The depth grid $\mathcal T$ contains the powers of
two up to $T$ and $T$ itself.

\needspace{11\baselineskip}
\begin{pwtheorem}[Risk reversal by depth selection]\label{thm:selection}
Under Theorem~\ref{thm:local-crossover}, take sufficiently large
fixed $q,r,M$, $T\asymp u_\star$ and $b,p\ge T$ in rounded
arithmetic. Adaptive Loop attains the minimax
risk order $r_n$ over $\mathcal H_d^s(H)$.

Let $f_n=f_\star+\eta_n\varphi$ be as in
Theorem~\ref{thm:local-crossover}, with $\varphi$ fixed. If
$v_n=\log(en)/n\ll\eta_n^2\ll r_n$, then at $f_n$
\begin{equation}\label{eq:adaptive-order}
 R_{\rm AL}\ll R_U\asymp_\varphi\eta_n^2\ll R_L\asymp r_n,
\end{equation}
where $x_n\ll y_n$ means $x_n/y_n\to0$.

For any prespecified depth $t_n\le T$, if full loop
least squares has worst-case risk $O(r_n)$, its risk
at $f_n$ is of order $r_n$.
\end{pwtheorem}

On these weak interactions, Untied has lower risk
than Loop. Selecting depth by validation reverses
the ordering without knowledge of the interaction
strength (Figure~\ref{fig:resource}(b)).

\begin{proof}[Proof sketch]
\textbf{Loop and Untied.}
At depth $T$ the cost of fitting noise near $f_\star$
is of order $T/n\asymp r_n$. Untied can fit the affine
trend at cost $O(v_n)$, but under the cap it misses
a fixed fraction of the interaction in squared error.
Since $v_n\ll\eta_n^2\ll r_n$, this gives the last two
risk orders in~\eqref{eq:adaptive-order}.

\textbf{Adaptive Loop.}
A depth-$t$ loop can retain the affine trend
and scale an approximation of $\varphi$ by $\eta_n$.
Conditional on training, validation compares fixed
predictors. The resulting risk bound is
\begin{equation}\label{eq:select-bound}
 R_{\rm AL}\lesssim_\varphi v_n+
 \min_{t\in\mathcal T}\left\{\eta_n^2 t^{-2s/d}+\frac tn\right\}.
\end{equation}
The grid contains a depth $t\asymp(n\eta_n^2)^{d/(2s+d)}$
that balances the terms in braces. Both are
$o(\eta_n^2)$ since $n\eta_n^2\to\infty$. Over the whole ball,
comparison with $T$ gives the minimax rate.

\textbf{A single depth.}
Theorem~\ref{thm:smooth-risk} bounds worst-case risk below
by a multiple of $t_n^{-2s/d}$. Attaining the minimax
rate forces $t_n\asymp T$, hence the same noise cost
as Loop at $f_n$.
\end{proof}

\paragraph{The cost of matching Untied.}
A prespecified depth can match the local risk of
Untied only if $t_n=O(n\eta_n^2)$. Beyond this scale
the noise cost alone exceeds the untied risk.
The resulting lower bound $(n\eta_n^2)^{-2s/d}$ on
worst-case risk is sharp up to constants for each
given signal sequence (Appendix~\ref{app:positive-depths}).

\section{Numerical Illustrations}\label{sec:experiments}
We first isolate the two effects behind risk reversal.
Finer resolution improves approximation on smooth
targets, while deeper loops fit more noise on an affine
target. We then compare Loop and Untied across signals
of equal variance and examine how depth selection
changes their ranking on a weak interaction.
\begin{figure}[htbp]
\centering
\begin{minipage}[t]{0.613\textwidth}
\includegraphics[width=\linewidth]{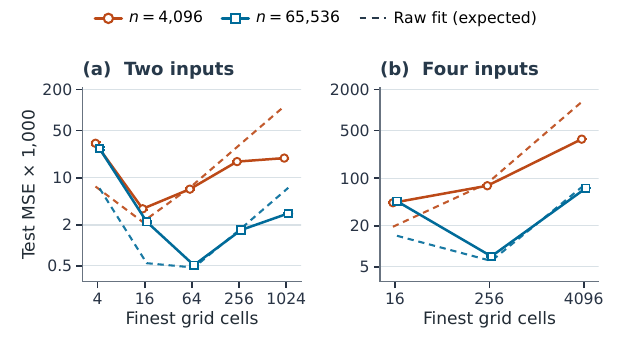}
\caption{Mean squared error (MSE) on smooth interactions.
Solid curves give test MSE on 8192 fresh inputs and dashed
curves its expectation before clipping and quantization.
Both axes are logarithmic. Bars give one standard error
across 32 paired draws.}
\label{fig:resolution}
\end{minipage}\hfill
\begin{minipage}[t]{0.351\textwidth}
\includegraphics[width=\linewidth]{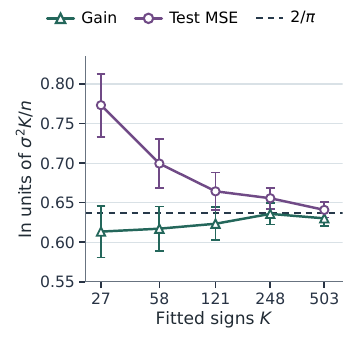}
\caption{Training gain and test MSE on an affine target
at $n=16384$. Both are divided by $\sigma^2 K/n$.
The dashed line marks their common limit $2/\pi$.
Bars show one standard error across 24 paired draws.}
\label{fig:sign-gain}
\end{minipage}
\end{figure}

\subsection{Resolution on smooth targets}\label{sec:moments}
For $s=2$ and $d\in\{2,4\}$, we take uniform inputs,
noise level $\sigma=0.2$ and the interaction
\[
 f(x)=4\sum_{i=1}^{d/2}(x_{2i-1}-1/2)(x_{2i}-1/2).
\]
On a grid of $m$ cells, local linear projection leaves
only products of deviations from the cell centers.
The squared bias $d m^{-4/d}/18$ balances the variance
of order $m/n$ at $m\asymp n^{d/(4+d)}$, the resolution
in Theorem~\ref{thm:smooth-risk}.

Figure~\ref{fig:resolution} shows how this balance shifts with
sample size. As $n$ rises from 4096 to 65536, the
grid with the lowest test MSE grows from 16 to 64
cells in two dimensions and from 16 to 256 in four.
At the latter resolution, the raw fit has mean MSE
$0.0060$ (SE $0.00006$), close to the predicted $0.0061$
(Appendix~\ref{app:momentstudy}).

Precision also affects the choice of grid. In four
dimensions, rounding accounts for most of the error
on the coarsest grid at $n=65536$. At 256 cells,
distributing the same records across more weights
preserves predictions with 14 fractional bits per
weight and 32 per state coordinate
(Appendix~\ref{app:shorttest}).
\subsection{The cost of fitting noise}
On an affine target, the explicit fit of
Section~\ref{sec:gain-rule} uses $K$ signs and a shared amplitude
to fit the residuals. The resulting training gain and
prediction error have the same leading term,
$(2/\pi)\sigma^2 K/n$.

Figure~\ref{fig:sign-gain} compares the gain over affine least
squares with test MSE against the true function
as depth increases from 32 to 512. In units of
$\sigma^2/n$, the estimated slopes against $K$ are
$0.632$ and $0.634$, respectively. Both 95\% intervals
contain the theoretical slope $2/\pi\approx0.637$
(Appendix~\ref{app:gainstudy}).

\subsection{Risk ordering at fixed signal variance}\label{sec:adam}
We hold signal variance at $2/9$ and noise level at
$\sigma=0.2$ across four targets. With a cap of 256
coefficients, Adam fits an eight-step loop of widths
$(8,11)$ and eight untied architectures. Both families
use validation to select their fits.

\begin{table}[!htbp]\centering\small
\caption{Test MSE times 1000 at a cap of 256 coefficients.
Each of 32 paired draws uses 16384 training and 8192 validation
samples. Paired $t$ intervals for loop minus untied have nominal
95\% joint coverage across all 24 settings in Table~\ref{tab:grid} (Appendix~\ref{app:comparison}).}
\label{tab:matched}
\setlength{\tabcolsep}{3.3pt}
\begin{tabular*}{\columnwidth}{@{\extracolsep{\fill}}lrrr@{}}\toprule
Signal & Loop & Untied & Paired interval\\\midrule
Affine & $0.126$ & $0.079$ & $[0.018,\, 0.076]$\\
Rotated quadratic & $1.34$ & $2.45$ & $[-1.47,\, -0.73]$\\
Interaction & $1.19$ & $2.07$ & $[-1.11,\, -0.63]$\\
Periodic & $29.6$ & $36.4$ & $[-15.2,\, 1.6]$\\
\bottomrule\end{tabular*}
\end{table}
Untied has lower mean test MSE on the affine
target (Table~\ref{tab:matched}). Loop reduces MSE by $45\%$
on the rotated quadratic and $42\%$ on the interaction.
The paired interval for the periodic signal includes zero.

The coefficient cap limits the depth available to
Untied. Untied has lower affine error
at all three caps (128, 256 and 512), while Loop's
advantage on both quadratics is largest at 256
(Appendix~\ref{app:comparison}, Table~\ref{tab:grid}). With longer training on the rotated
quadratic and comparable forward work, Loop has
lower error than each shallow fit. Giving all eight
blocks independent weights lowers the error further
and uses 1609 coefficients (Appendix~\ref{app:comparison}, Table~\ref{tab:longrun}).

\subsection{Depth selection on a weak interaction}\label{sec:sweep}
We vary the depth while holding the interaction
shape fixed. With $z_i=x_i-1/2$ and $s=2$, take
\[
 f(x)=\sqrt{2/3}\sum_{i=1}^4 z_i+
 \eta\,6\sqrt2(z_1z_2+z_3z_4),
\]
where $n=3N/2$ counts $N$ training and $N/2$
validation observations. The squared strength
$\eta^2=\sqrt{v_n r_n}$ lies midway on a log scale between
the two risk scales in Theorem~\ref{thm:selection}. With known
coefficients, both families can capture $96\%$ of the
interaction's squared norm (Appendix~\ref{app:ridge-example}).

We fit each architecture with Adam from one
start under a cap of 640 coefficients and retain
the checkpoint with the lowest training loss. Loop uses
depth $\sqrt N/2$. Adaptive Loop selects among
powers of two up to this depth by validation.
Untied selects its architecture by training loss.

\begin{table}[!htbp]\centering\small
\caption{Weak interaction. Mean test MSE times 1000
over 128 paired draws per training size $N$. The first
three rows use the selection rules of Theorem~\ref{thm:selection}
on the fitted candidates. The last two change one
rule at a time. Table~\ref{tab:depth-paired} (Appendix~\ref{app:window}) gives paired intervals.}
\label{tab:depth-example}
\setlength{\tabcolsep}{3pt}
\begin{tabular*}{\columnwidth}{@{\extracolsep{\fill}}lrr@{}}
\toprule
Fit and selection rule & $N=4096$ & $N=16384$\\
\midrule
Adaptive Loop & $0.643$ & $0.203$\\
Untied & $0.707$ & $0.237$\\
Loop & $0.821$ & $0.248$\\
\midrule
Loop, depth by training loss & $0.803$ & $0.214$\\
Untied, shape by validation & $0.599$ & $0.206$\\
\bottomrule
\end{tabular*}
\end{table}

At both sample sizes, Adaptive Loop has lower
mean test MSE than Untied, which in turn has
lower mean MSE than Loop (Table~\ref{tab:depth-example}).
The gap between Loop and Untied narrows as
sample size grows. At $N=16384$,
the paired interval for Loop minus Untied includes
zero, and selecting depth by training loss also yields
lower mean error than Untied (Appendix~\ref{app:window}, Table~\ref{tab:depth-paired}).

The choice of untied architecture changes this
comparison. On 1024 fresh draws per size with
matched forward training work, validation lowers
loop error relative to depth selection by training
loss. When both families use validation, Untied
has lower mean error at both sizes (Appendix~\ref{app:work}, Table~\ref{tab:matched-work}).
Holding the fits fixed and selecting the untied
architecture by training loss restores Adaptive
Loop's advantage (Appendix~\ref{app:rules}, Table~\ref{tab:app-rules}).

\section{Discussion}\label{sec:discussion}
We compare looped and untied networks fitted by
least squares under a fixed coefficient cap. We
derive matching risk bounds that quantify how
depth improves approximation and increases the
cost of fitting noise. At the depth that balances
these effects, the loop attains the minimax rate
over a smoothness class but has higher risk than
the untied fit on a range of weak interactions.
Selecting depth by validation reverses this ordering
while preserving the minimax rate.

Under a common budget of weight bits, the two
families have the same worst-case risk order
(Proposition~\ref{prop:equalbits}). Whether adaptive depth retains
a local advantage under this budget remains open.
A second direction is to quantify how accurately
each candidate must be fitted for the risk reversal
to persist when both families use validation to
select their architectures.

\section*{AI Disclosure Statement}
The authors conceived the study and developed its central ideas.
GPT-6.3~Astra
assisted with proof refinement and verification, experimental
design and implementation, and manuscript review and polishing.
The authors independently checked the mathematical arguments
and experimental results and take full responsibility for the
final manuscript.
\pdfbookmark[1]{References}{references}

\clearpage

\appendix
\section*{Appendices}
\pdfbookmark[1]{Appendices}{appstart}

The multiscale construction and the risk bounds are in
Appendix~\ref{app:common-tools}. Appendix~\ref{app:affine-proofs}
proves the cost of fitting noise, Appendix~\ref{app:precision}
accounts for rounding, and Appendix~\ref{app:nonaffine}
derives the reversal near affine targets. Appendix~\ref{app:adaptive}
proves the depth selection result, and Appendix~\ref{app:experiments}
gives the numerical protocols.

\section{Approximation and Risk Bounds}\label{app:common-tools}
Constants may depend on the fixed resources and $\kappa$ and are uniform in
$n$ and the horizon subject to the stated bounds. At balance we fix
$0<c_-\le u/u_\star\le c_+<\infty$ for all sufficiently large $n$.
Implicit constants and thresholds may depend on $c_-,c_+$. In
Theorem~\ref{thm:local-crossover} they may also depend on $f_\star$ and,
for the second bound, on $\varphi$.
We write $\asymp_f$ to allow dependence on the fixed truth.
Logarithms are natural unless a base is specified.

\subsection{Realizing multiscale estimates at fixed width}\label{app:dependencies}

Here and below $d,s,H$ are fixed, $s>1$. We give a construction for
both arithmetic models. A precision requirement on $b,p$ is vacuous
in the real model. We count every application of the same block,
including control operations. Coefficient bounds are fixed. On the retained inputs the
state range is fixed as well.

\begin{pwlemma}[Storage and evaluation of polynomial differences]\label{lem:multicode}
Let $J\ge0$ be an integer, $m=2^{Jd}$, $L=\lceil sJ\rceil$, and
$e_j=L+J-j$. On each level-$j$ dyadic cube $C$ with lower corner
$x_C$, prescribe a polynomial in $t=2^j(x-x_C)$ of total degree
at most $k=\lceil s\rceil-1$. Each coefficient is a multiple of
$2^{-e_j}$ of magnitude at most $A2^{-js}$, for fixed $A\ge1$.
Let $P$ sum these polynomials over the unique nested cubes
containing the input, taking right-hand cells at internal boundaries.
There are fixed widths and coefficient bound, and a constant $C_*$,
depending only on $d,s,A,H$, such that if
$\min(T,b,p)\ge C_*m$ one loop output $g$ satisfies
\[
 \|g-\pwclip_H P\|_2\le C2^{-Js}.
\]
Only a single encoder bias need vary with the records and $J$.
The same conclusion holds with exact arithmetic for $T\ge C_*m$.
\end{pwlemma}

\begin{proof}
\textbf{Storage.}
At level $j$, order the cubes by the first $j$ bits of each
coordinate, concatenated in coordinate order, most significant bit first.
Store each coefficient as a sign and a binary integer in units of
$2^{-e_j}$. Its magnitude is at most $A2^{1+(s+1)(J-j)}$ in these units.
Use a fixed binary code for digits and end markers for coefficients,
records and levels. Since the number of monomials is fixed, the records cost
\[
 O\!\left(\sum_{j=0}^J 2^{jd}(1+J-j)\right)
 =O\!\left(m\sum_{i\ge0}(1+i)2^{-id}\right)=O(m)
\]
bits. Unary headers for $j,e_j$ and the iteration counts below
depend only on $J$ and the fixed parameters. They cost at most
a polynomial in $J+1$, hence $O(m)$ bits.

\noindent\textbf{Input digits.}
Set $D=J+L+2$ and $h=2L+\lceil\log_2(dD+1)\rceil+3$.
Start each coordinate at $v=x_i$ or $Q_p(x_i)$. Repeat $D$ times
\[
 w\gets(2v-1)_+,\qquad w\gets\min(2w,1)\ \text{($h$ times)},\qquad
 a\gets w,\qquad v\gets 2v-a .
\]
Save each bit $a$. At step $\ell$ the ideal remainder
$\{2^{\ell-1}x_i\}$ is uniform. Exclude endpoints and inputs for which
any such remainder is within $2^{-h}$ of $1/2$. The excluded volume
is at most $2dD2^{-h}\le C2^{-2L}$.
If earlier digits agree, the remainder error is at most
$2^{\ell-1-p}\le2^{-h-3}$ for $p\ge D+h+2$, and zero in exact arithmetic.
Thus $w$ starts at zero or above $2^{-h}$, giving the correct bit
by induction. All these operations preserve the state grid.
The first $j$ digits locate the cube. The remaining $D-j$ digits
approximate each local coordinate to $2^{j-D}$. The gradient bound
$C2^{-js}$ on each local polynomial limits the total error to
$C\sum_{j=0}^J2^{-js}2^{j-D}\le C2^{-L}$.

\noindent\textbf{Lookup and evaluation.}
Use finite control and a fixed number of binary stacks with push, pop,
head and empty tests. To form the zero-based rank at level $j$, start
with an empty stack and replace its length $z$ by $2z+a$ for each
address bit $a$. Transfer two tokens per popped token to a spare
stack, append $a$ tokens and exchange roles. After $i$ bits the
length is less than $2^i$, so the cost is $O(2^{jd})$ by summation.
Scan the level once, popping one token per skipped record. At rank
zero copy the next record and skip to the level marker. This takes
constant work per symbol, apart from arithmetic on the selected record.

For a monomial of degree $h'\le k$ the denominator divides
$2^{e_j+h'(D-j)}$, hence divides $2^{L+J+kD}$. Use the latter
common denominator. The absolute coefficient bounds are summable
over levels, so all products and partial sums need $O(J+1)$ bits.
Add low bits first with a carry and multiply by adding shifted
copies for the set bits. Transfers to spare stacks implement
reversal, copying and restoration. Reusing space for each product,
including unary shift counts, takes $O(J+1)$ bits per working stack
and polynomial time in $J+1$ over the $J+1$ selected records.

Fix a power of two $B_0$ larger than the sum of absolute coefficient
bounds over all levels. Divide the positive and negative parts of
the result by $B_0$ and emit each into a register, reading fractional
bits from least to most significant by $z\gets(z+a)/2$ from zero.
Read out $B_0$ times the difference and clip at $H$. Halt with these
registers fixed. The stream and unary rank take $O(m)$ space.
The scan, rank computations and all remaining operations take
$O(m)+\operatorname{poly}(J+1)=O(m)$ steps.

\noindent\textbf{One shared block.}
Encode a stack with top bit $a_1$ by
$S=\sum_{i=1}^l(1+2a_i)4^{-i}$. The encoder loads the stream
as one bias, copies the input and initializes a one-hot control.
With $[t]_0^1=t_+-(t-1)_+$, the nonempty and top-one tests are
$[4S]_0^1$ and $[4S-2]_0^1$. Indeed, a nonempty stack with top
zero lies in $[1/4,1/2)$ and one with top one in $[3/4,1)$.
Pushing $a$ gives $(S+1+2a)/4$ and popping it gives $4S-1-2a$.

Each instruction takes three calls of~\eqref{eq:block}.
First store the stack tests. Next form one flag per branch from its
binary literals, including the control state, phase and any required head
bits. The conjunction of $l$ literals is their sum minus $l-1$, passed
through a ReLU. Finally apply the assignments of the unique active
branch and update the control. In particular the popped digit is fixed
by that branch. For a flag $b'$, gate a positive part by
$E_{b'}(t)=(t-C(1-b'))_+$, with a fixed integer $C$ exceeding all
arguments on the register cube. An affine increment $t$ uses
$E_{b'}(t)-E_{b'}(-t)$. Gate the tests by the first phase bit,
rotate the three phase bits linearly and overwrite tests and flags
by their gated formulas, zero outside their respective phases.
The halt branch leaves the data unchanged. All increments are thus
sums of ReLUs of affine forms in the old state, with fixed dyadic
coefficients and fixed widths.

On the retained inputs all registers lie in $[0,1]$. A stack of
length $l$ needs $2l$ fractional bits. The final registers need at
most $L+J+kD+\log_2 B_0$ such bits. Enlarging $C_*$ therefore
covers the stream bias, all stored values, the digit condition
$p\ge D+h+2$ and all calls. Further calls preserve the output.
Clipping is nonexpansive on the retained inputs and bounds the
error by $2H$ elsewhere. Hence
$\|g-\pwclip_H P\|_2^2\le C(2^{-2L}+dD2^{-h})\le C'2^{-2Js}$.
Zero padding permits larger widths.
\end{proof}

\noindent\textbf{Width accounting for a given program.}
Use $D_0$ data coordinates including $h_0$ stacks, $N_0$ control
states and $R_0$ branches including halt. Split arithmetic into
elementary steps, copying a bit to a stack by branching on the bit.
With $E_b(t)=(t-C(1-b))_+$, an affine assignment $z\gets\ell$,
including a push or pop on a specified branch, has increment
$E_b(\ell-z)-E_b(z-\ell)$. For $z\ge0$ the increments for
$z\gets(\ell)_+$ and $z\gets\min(2z,1)$ are $E_b(\ell)-E_b(z)$
and $E_b(z)-E_b(2z-1)$. Thus two units per destination
and branch suffice. Counting phase, test and branch registers
gives $q=D_0+N_0+3+2h_0+R_0$. Tests, flags and register
clearing use at most $4h_0+R_0+q$ hidden units, in addition
to $2R_0(D_0+N_0)$ for assignments.

\noindent\textbf{Approximation by differences.}
Let $P_j$ be the cellwise $L^2$ projection onto polynomials of
degree at most $k$, with $P_{-1}=0$. On the unit cube let $v$
list the monomials and $G=\int vv^\top$. The matrix $G$ is
positive definite. After rescaling, the coefficient map
$h\mapsto G^{-1}\int vh$ and the projector are bounded in sup norm,
uniformly in the cell. Reproduction of the Taylor polynomial gives
$\|P_jf-f\|_\infty\le C2^{-js}$, using cellwise limits at faces.
Thus on a level-$j$ cell $C$ the local coefficient vector $d_C$ satisfies
\[
 \|d_C\|_\infty\le C'\|(P_j-P_{j-1})f\|_{\infty,C}
 \le A_0 2^{-js}
\]
for fixed $A_0\ge1$, including the root. Round toward zero at mesh
$2^{-e_j}$. The accumulated error is at most
$C\sum_j2^{-e_j}\le C'2^{-Js}$. Since the differences telescope
to $P_Jf$, Lemma~\ref{lem:multicode} with $A=2A_0$ and clipping give
\begin{equation}\label{pw:eq:approxinput}
 \sup_{f\in\mathcal H_d^s(H)}\inf_{g\in\mathcal L}
 Q_f(g)\le C u^{-2s/d}.
\end{equation}
Here $\mathcal L$ is the loop class at resolution $u$.
Choose the largest $J$ with $C_*2^{Jd}\le u$ so $2^{Jd}\asymp u$,
or use zero if no level fits.

\subsection{Uniform covering and Gaussian risk bounds}\label{pw:sec:upper}
\begin{pwlemma}[Compactness and covering of the full untied union]\label{pw:lem:geometry}
For fixed $B,M,d,H$ with a nonempty $\pwU_B$, the class $\pwU_B$ is compact in $C([0,1]^d)$ under the uniform norm. Every member is continuous and finitely piecewise affine. There are fixed finite $A_B,V_B$ such that
\[
 \log N(\delta,\pwU_B,\pwnorm{\cdot}_\infty)\le V_B\log(A_B/\delta),
 \qquad 0<\delta<1.
\]
\end{pwlemma}
\begin{proof}
The budget permits finitely many shapes. For each, induction over
the layers gives uniformly bounded states and a Lipschitz map
from the compact parameter box to $C([0,1]^d)$ in sup norm.
Its image is compact and has a $\delta$-cover of size at most
$(1+C_B/\delta)^B$ by a rectangular mesh. Sum over shapes.
Each affine operation preserves piecewise affinity on a common
refinement, and each ReLU or clip adds only finitely many cuts.
\end{proof}

\begin{pwlemma}[A shared block has an exponential parameter sensitivity bound]\label{pw:lem:sensitivity}
For fixed $q,r,d,M$, there are $C<\infty$ and $\Lambda>1$ such that
\begin{equation}\label{pw:eq:sensitivity}
\pwnorm{g_\theta-g_{\theta'}}_\infty
\le C(T+1)\Lambda^T\pwnorm{\theta-\theta'}_\infty.
\end{equation}
Consequently, for another fixed $A$,
\begin{equation}\label{pw:eq:loopcover}
\log N(n^{-4}/2,\pwG_L(q,r,T),\pwnorm{\cdot}_\infty)
\le A\{T+\log(en)\}.
\end{equation}
\end{pwlemma}
\begin{proof}
Set $\delta=\|\theta-\theta'\|_\infty$ and $\Lambda=2+qrM^2$.
By~\eqref{eq:block},
$\|\Phi_\theta(z)\|_\infty\le(\Lambda-1)\|z\|_\infty+rM^2+M$,
so the bounded encoder gives $\|z_t\|_\infty\le C\Lambda^t$.
The ReLU contraction gives, for $e_t=\|z_t-z'_t\|_\infty$,
\[
 e_t\le\Lambda e_{t-1}+C\delta(1+\|z'_{t-1}\|_\infty),
 \qquad e_0\le(d+1)\delta .
\]
Dividing by $\Lambda^t$ and summing yields $e_T\le C(T+1)\Lambda^T\delta$.
The affine readout and clipping preserve this order. A parameter
mesh of step $c\epsilon/((T+1)\Lambda^T)$ in $D_L(q,r)$ fixed
dimensions has log size $O(T+\log(1/\epsilon))$ for
$0<\epsilon<1/2$. Set $\epsilon=n^{-4}/2$.
\end{proof}

\begin{pwlemma}[Full-class Gaussian MLE oracle bound]\label{pw:lem:upper}
Let $\pwG_n$ be deterministic. Suppose $|f|,|g|\le H$ for $g\in\pwG_n$ and
\[
 \log N(n^{-4}/2,\pwG_n,\pwnorm{\cdot}_\infty)\le A \rho_n,
 \qquad \rho_n\ge\log(en).
\]
A full-class approximate MLE with squared-loss tolerance $\kappa/n$ obeys
\begin{equation}\label{pw:eq:generalupper}
 \pwE_fQ_f(\widehat f_n)
 \le5\inf_{g\in\pwG_n}Q_f(g)+C\frac{\rho_n+1+\kappa}{n}+O(n^{-4}),
\end{equation}
where $C$ depends only on $A,H,\sigma$. In particular the bound is $O(\rho_n/n)$ at a representable truth or at one with a uniform $O(n^{-4})$ approximant in $\pwG_n$.
\end{pwlemma}
\begin{proof}
Set $\delta=n^{-4}$. Choose one representative from each occupied
$\delta/2$-ball to obtain a deterministic internal $\delta$-net of size
$N\le e^{A\rho_n}$. For a representative $g$ write $v=g-f$,
$Q=\pwE v^2$, $Q_n=\pwPn v^2$ and $V_n=2\pwPn(\varepsilon v)$.
Since $v^2\le4H^2$ and $\operatorname{Var}(v^2)\le4H^2 Q$,
Bernstein's inequality gives, except with probability $2e^{-t}$,
\[
 |Q_n-Q|\le\sqrt{8H^2Qt/n}+(8H^2/3)t/n
       \le Q/2+8H^2t/n.
\]
Conditionally on the inputs, $V_n$ is Gaussian with variance $4\sigma^2Q_n/n$. Outside another $2e^{-t}$ event,
\[
 |V_n|\le\sqrt{8\sigma^2Q_nt/n}\le Q_n/4+8\sigma^2t/n.
\]
Thus, with $t=\log(4N)+x$, simultaneously for all centers with probability at least $1-e^{-x}$,
\begin{equation}\label{pw:eq:twosidedcontrast}
 \frac38Q-(6H^2+8\sigma^2)t/n
 \le Q_n-V_n
 \le\frac{15}{8}Q+(10H^2+8\sigma^2)t/n.
\end{equation}
Write $D=2\delta(\pwPn|Y|+H)$. Passing to a representative
changes $L_n$ by at most $D$ and $Q_f$ by at most $4H\delta$.
Since $Q_n-V_n=L_n(g)-L_n(f)$, comparison of the representatives
of $\widehat f_n$ and any $g\in\pwG_n$ in~\eqref{pw:eq:twosidedcontrast}
using~\eqref{pw:eq:mle} gives
\[
 \tfrac38 Q_f(\widehat f_n)
 \le \tfrac{15}8 Q_f(g)+16(H^2+\sigma^2)t/n+
      \kappa/n+2D+9H\delta .
\]
Take the infimum over $g$, subtract the random remainder
$2D+9H\delta$ and integrate the tail in $x\ge0$.
Since $\pwE D=O(\delta)$, multiplication by $8/3$ gives~\eqref{pw:eq:generalupper}.
\end{proof}

\subsection{Finite families and fixed weight precision}\label{app:finite-family}
\begin{pwlemma}[Finite-family Gaussian oracle inequality]\label{lem:finitebits}
Let $\mathcal F$ be a deterministic finite set of $N$ functions bounded by $H$, and let $|f|\le H$. An empirical squared-loss minimizer up to $\tau\ge0$ satisfies
\[
 \mathbb E_f\|\widehat g-f\|_2^2
 \le5\min_{g\in\mathcal F}\|g-f\|_2^2
 +\frac{48(H^2+\sigma^2)\{\log(4N)+1\}}{n}
 +\frac83\tau.
\]
\end{pwlemma}
\begin{proof}
Use $\mathcal F$ itself in~\eqref{pw:eq:twosidedcontrast}.
The preceding comparison holds with $\delta=D=0$ and
$\kappa/n$ replaced by $\tau$. Integrating at $t=\log(4N)+x$
and multiplying by $8/3$ gives the claim since $16\cdot8/3\le48$.
\end{proof}

{For the wider loop of Theorem~\ref{thm:words}, at $T\asymp N$ and
$p\asymp\log N$ the stored state uses $O(\sqrt N\log N)$ bits. Dense evaluation
takes $\Theta(N^2)$ multiplications per input because each of $\Theta(N)$
steps uses $\Theta(N)$ matrix entries. For $s=2$ and $d=4$, balance requires
$N\asymp\sqrt n$ and at least $\frac14\log_2 n-O(1)$ fractional state bits.
With this precision, growing $N$ to order $n^{3/4}$ raises the noise cost
to order $n^{-1/4}$, whereas the multiscale estimate still attains $n^{-1/2}$.}
\paragraph{Proof of Theorem~\ref{thm:words}.}\label{app:wordproof}
Write $D_p=2^{dp}$ and let $\mathcal L$ denote the full loop class.
Its log cardinality is $O(N)$, since $D_L(q,r)=O(N)$ and the
coefficient alphabet is fixed. We work in squared $L^2$ loss
by~\eqref{pw:eq:metric}.

\emph{A common partition.}
For floored inputs all predictors are constant on each of the $D_p$
grid cubes. For exact inputs write $x=2^{-p}(j+z)$ in such a cube,
$z\in[0,1)^d$. An encoder row $2^{-b}(Ax+c)$ with integer $A,c$
crosses a threshold $2^{-p}t$ only at
$Az=2^b t-Aj-2^p c\in\mathbb Z$.
Cut the unit cube by all integer levels of all admissible nonzero
$A$. There are finitely many cuts depending only on $d,b,M$.
Replicate this partition in every grid cube. Ignoring null faces,
the resulting cells are common to every encoder, and the network
has no later access to the input. Thus in either model every output
is constant on the same partition $\mathcal P$ of size $O(D_p)$.

For $f(x)=\gamma x_1$ in the ball, $\gamma\ne0$, the best cellwise
constant squared error is $c\gamma^2 2^{-2p}$, where $c>0$ is the
integrated within-cell variance of $z_1$ on the reference partition.
The sampling and packing arguments of Appendix~\ref{app:generalfit}
give the other lower bounds $r_n$ and $N^{-a}$, using
$\log|\mathcal L|=O(N)$ for the packing. This proves the minimax
lower bound. For $p\le 1$ clipping gives the matching upper bounds. Take $p\ge2$ below.

\emph{Storing and reading the records.}
Replace the program stack of Lemma~\ref{lem:multicode} by an
$l\times l$ binary array $A$ of second-layer weights,
$l=\lceil\sqrt{C N}\rceil$. Pad the stream after its stop instruction.
Keep one-hot row and column pointers $u,v$ starting at position one
and a zero queue $z$ of length $l$. Each request has three phases.
On load flag $b'$, add to queue position $j$ the quantity
\[
 \sum_{i=1}^l A_{ij}(u_i+v_1+b'-2)_+ .
\]
This loads the active row at the first column only. Latch $z_1$
into a cleared bit register, then shift the queue left with zero fill.
Advance $v$ cyclically and advance $u$ only on a wrap of $v$.
On shift flag $c$, the units $(z_i+c-1)_+$ transfer each bit
by subtracting it at the source and adding it at the destination,
discarding the head. Use the same rule cyclically for the pointers,
adding the literal $v_l$ for the row update. Thus $l$ requests
empty the queue before the next load. The reader pauses during
computation. Loading, latching and the three shifts use
$3l+O(1)$ registers and $4l+O(1)$ hidden units, with fixed
coefficient precision.

Keep the address rank in binary, low bit on top, without leading
zeros. To skip a record, pop the trailing zeros, replace the next
one by zero (omit it if last) and restore the popped bits as ones.
Zero rank is the empty stack. Starting at rank $k'$, at most
$\sum_{i\ge1}\lfloor k'/2^i\rfloor\le k'$ zeros are popped in
the entire countdown. A spare stack counts zeros at each step.
Hence lookup still costs $O(m)$ calls for
$m=2^{Jd}$ finest cells.

\emph{Input and state precision.}
Copy the input into the rounded state and use
$L'=\min\{p,\lceil(a+3)\log_2 N\rceil\}$ digits per coordinate.
Generate $2^{-L'}$ by halving one.
For each bit, start at $[2v-1+2^{-L'}]_0^1$ on remainder $v$,
apply $L'$ saturated doublings, and subtract the bit from $2v$
as in Lemma~\ref{lem:multicode}. For $L'=p$ this is exact
including ties. For $L'<p$, before the first incorrect digit $i$,
the stored remainder is the ideal one floored at precision $p-i+1$.
This preserves the comparison with $1/2$. A wrong bit therefore
requires the ideal remainder to lie in $(1/2-2^{-L'},1/2)$.
The exceptional volume is $O(dL'2^{-L'})=o(N^{-a-1})$ in this case.

Take the largest $m=2^{Jd}\le\min(N,2^{dL'/s})$,
also imposing $m\le u_\star$ for the minimax estimator.
Then $J\le L'$ and $L=\lceil sJ\rceil\le L'$.
On correctly decoded inputs the first $J$ digits select the true
cells. Truncating the local coordinates changes the sum by at most
$C2^{-L'}\sum_{j=0}^J2^{(1-s)j}=O(2^{-L'})$.
The common denominator $2^{L+J+kL'}$ of Lemma~\ref{lem:multicode}
requires only $O(L')$ working bits per stack.

Split each stack into a fixed number of segments of
$\lfloor L'/2\rfloor$ bits, each with a companion stack initialized
from the stream with one token per free slot. A push consumes a
token and a pop restores one. Move to the next segment before pushing onto a full segment and
back on emptying it, tracking the segment in the finite control.
Each segment uses at most $L'\le p$ fractional places in the
base-four encoding. Emit the final scaled registers to $L'$ places,
adding $O(2^{-L'})$ error. The stream and call counts are
$O(m)+\operatorname{poly}(L')=O(N)$, including digit extraction
and arithmetic. Fixed $C_1,C_2$ large enough cover the widths and
calls, and the halt state preserves the output.

All coefficients outside the array are fixed dyadics.
The squared cost of truncation and the exceptional set is
$O(2^{-2p}+N^{-a})$ by clipping. Applying the moment bound in
Appendix~\ref{app:generalfit} gives the minimax upper bound
$O(m^{-a}+m/n+2^{-2p}+N^{-a})=O(r_n+N^{-a}+2^{-2p})$.
With $m\asymp\min(N,2^{dL'/s})$ and population records, the same construction
gives $g_0\in\mathcal L$ with $Q_f(g_0)\lesssim N^{-a}+2^{-2p}$.

\emph{Full least squares on a finite partition.}
Lemma~\ref{lem:finitebits} gives the upper bound with noise term
$N/n$. To obtain the other bound let $P$ denote expectation for
one observation and $\pi_C=P(X\in C)$. Set
\[
 W^2=\sum_{C\in\mathcal P}
 \frac{\{(\pwPn-P)(Y\mathbf1_C)\}^2+
 H^2\{(\pwPn-P)\mathbf1_C\}^2}{\pi_C}.
\]
Since $\pwE(Y^2\mid X)\le H^2+\sigma^2$,
$\pwE W^2\le(2H^2+\sigma^2)|\mathcal P|/n$.
Expanding the loss difference cellwise and applying Cauchy--Schwarz
gives simultaneously for all $g,h\in\mathcal L$,
\[
 \big|L_n(g)-L_n(h)-Q_f(g)+Q_f(h)\big|
 \le 2\sqrt2\, W\|g-h\|_2 .
\]
Indeed the cell multipliers are $-2(g-h)$ and $(g-h)(g+h)$,
with $|g+h|\le2H$. Take $g=\widehat g$ and $h=g_0$.
By~\eqref{pw:eq:mle},
\[
 Q_f(\widehat g)\le Q_f(g_0)+\kappa/n+
 2\sqrt2\,W\big(\sqrt{Q_f(\widehat g)}+\sqrt{Q_f(g_0)}\big)
 \le \tfrac12 Q_f(\widehat g)+2Q_f(g_0)+6W^2+\kappa/n .
\]
Taking expectations gives the $D_p/n$ term.

\emph{Matching noise lower bound.}
Let $K$ be the largest power of two at most $\min(N,D_p)$.
If $N<u_\star$, then $K/n\le N^{-a}$. If $K/n\le C_0 2^{-2p}$
for a sufficiently large fixed $C_0$, the state lower bound suffices.
Otherwise $N\ge u_\star$, $n\le N^{a+1}$, $K\to\infty$ and $K=o(n)$.
Indeed if $D_p<N$ then $K=D_p$ and $K^{1+2/d}>C_0 n$.

At $f=0$, use $\log_2 K$ leading digits distributed among the
coordinates, at most $L'$ per coordinate, to index $K$ equiprobable
cells. This is possible since $K\le2^{dL'}$. The probability of any training address error is zero for
$L'=p$ and at most $n\,o(N^{-a-1})=o(1)$ otherwise.
Use the same reader and countdown to select one of $K$ stored signs.
Emit that sign times a power of two
$\alpha\in[c,2c]\sqrt{K/n}$ for small fixed $c>0$.
For $C_0$ large enough $2^{-p}\le c\sqrt{K/n}$, so the amplitude
is exact by $O(\log n)=O(\log N)$ halvings from one. It is below
$H$ eventually. A mode bit selects this program, which uses
$O(K)+\operatorname{poly}(\log N)$ bits and calls.

For the ideal cells let $N_j$ be the counts and $Z_j$ the noise
sums. The expected fraction with $N_j<n/(2K)$ is at most
$4K/n=o(1)$. Conditional on the inputs, $\sum_j|Z_j|$ has mean
$\sigma\sqrt{2/\pi}\sum_j\sqrt{N_j}$ and variance at most $n\sigma^2$.
Thus $\sum_j|Z_j|\ge c_0\sqrt{nK}$ with probability tending to one
for some $c_0>0$. Choose the signs of $Z_j$ and $2c<c_0$, giving gain
$2\alpha\sum_j|Z_j|/n-\alpha^2\gtrsim K/n$.
Every full fit matches this up to $\kappa/n=o(K/n)$.
If $N\le D_p$, then $N\ge u_\star\gg\log(en)$ and Proposition~\ref{thm:transfermain} with $\rho_n=N$
applies by the finite count. If $D_p<N$, the partition inequality
with $h=0$ gives
\[
 K/n\lesssim\pwE[(L_n(0)-L_n(\widehat g))_+]
 \le 2\sqrt2\,(\pwE W^2)^{1/2}(\pwE Q_0(\widehat g))^{1/2}.
\]
Since $\pwE W^2\lesssim K/n$ this gives the same lower order.
Finally, if $N\ge u_\star$ and $p\ge C_2\log N$, then
$D_p\ge N$ and $2^{-2p}=o(N^{-a})$ with $N^{-a}\le N/n$ for $C_2$ large.
The zero-target lower bound and the full-fit upper bound give
$R_L(0)\asymp N/n$. \hfill$\square$

\subsection{Sharp risk bounds and local adaptation}\label{app:generalfit}
Write $a=2s/d$. We prove Theorem~\ref{thm:smooth-risk} and record
a local form. Constants below may depend on $d,s,H,\sigma$ and
the fixed architecture. Assume $H>0$.

\begin{pwproposition}[Adaptation to distance from affinity]\label{thm:heldout-adaptation}
Let $\mathcal F(R)$ be the subset of $\mathcal H_d^s(H)$ within
$L^2$ distance $R$ of the affine space. Under the width and range
conditions of Theorem~\ref{thm:smooth-risk}, for $u\ge\lceil\log_2(en)\rceil$
the minimax risk with outputs in $\mathcal L$ is comparable to
\[
 n^{-1}+\min\{R^2,\ n^{-2s/(2s+d)}+u^{-2s/d}\}.
\]
One estimator using known $s$ attains the upper bound for every
$R\ge0$ without using $R$.
\end{pwproposition}

\begin{proof}[Proof of Theorem~\ref{thm:smooth-risk} and Proposition~\ref{thm:heldout-adaptation}]
By~\eqref{pw:eq:metric} we may work in squared $L^2$ loss.
Write $R=\infty$ for the whole ball. Only the local assertion
requires $u\ge\lceil\log_2(en)\rceil$.

\paragraph{Multiscale estimator.}
Use $N=\lfloor n/2\rfloor$ observations. Choose the largest $J$ with
$C_*2^{Jd}\le\min(u,u_\star)$, returning zero as the multiscale
candidate if none exists. With $v,G$ from Appendix~\ref{app:dependencies},
on a level-$j$ cube $C$ estimate the
coefficient vector $\theta_C$ of $P_jf$ by
\[
 \widehat\theta_C=G^{-1}\frac{2^{jd}}{N}
 \sum_{i\le N}\mathbf1_{\{X_i\in C\}}v(2^j(X_i-x_C))Y_i .
\]
Since $\Pr(X\in C)=2^{-jd}$ and $\pwE(Y^2\mid X)\le H^2+\sigma^2$,
$\pwE\widehat\theta_C=\theta_C$ and
$\pwE\|\widehat\theta_C-\theta_C\|^2\le C'2^{jd}/N$.
Subtract the parent estimate after the substitution
$t\mapsto(t+\epsilon)/2$ for child index $\epsilon\in\{0,1\}^d$,
using zero at the root. This linear substitution has bounded norm.
Clip the differences coordinatewise to $[-A_02^{-js},A_02^{-js}]$
and round toward zero at mesh $2^{-e_j}$. Since the true differences
lie in these intervals, the root mean squared coefficient error is
$O(\sqrt{2^{jd}/N}+2^{-e_j})$ on every cell.

Condition on the records to apply Lemma~\ref{lem:multicode}.
Since $v$ is bounded and the cell probabilities sum to one,
the same error order holds for the estimated correction at a fresh input. Minkowski's
inequality over the sample and an independent input, followed by
geometric summation, gives
\[
 (\pwE Q_f(g))^{1/2}
 \le C\left[2^{-Js}+\sum_{j=0}^J
 \left(\sqrt{2^{jd}/N}+2^{-e_j}\right)\right]
 \le C'\left(2^{-Js}+\sqrt{2^{Jd}/n}\right).
\]
The first term covers projection and evaluation errors.
Since $2^{Jd}\asymp\min(u,u_\star)$, this gives
$\pwE Q_f(g)\lesssim u^{-a}+r_n$, also for the zero fallback
by boundedness. The finite record map is measurable. Computing
moments costs $O(n(J+1)+2^{Jd})$ real operations followed by
a linear scan of the digits. The resource bounds apply to the
returned network.

\paragraph{Local adaptation.}
Apply the root formula with basis $(1,x)$ to estimate $\Pi f$.
Its coefficients are bounded by $C_d H$ by the inverse Gram matrix.
Include this box in $[-M,M]^{d+1}$, truncate the estimates to it
and round inward on grids. With identity input storage, zero updates
and a clipped affine readout, the risk is at most
$C(R^2+n^{-1}+2^{-2b}+2^{-2p})$, omitting the grid terms in
exact arithmetic. Both grid terms are $O(1/n)$ under the local
precision condition. Conditional on training, select between this
fit and $g$ by least squares on the remaining observations.
Lemma~\ref{lem:finitebits} bounds the risk by five times the
smaller conditional risk plus $O(1/n)$. Taking expectations
gives the local upper bound.

\paragraph{Sampling lower bound.}
Two constants $\pm c/\sqrt n$ lie in every $\mathcal F(R)$.
Their sample KL divergence is $2c^2/\sigma^2$, giving a lower
bound of order $1/n$ by testing for small $c$.
Tile the domain with $m=l^d$ cubes with lower corners $x_i$.
Let $\psi_i(x)=\psi(l(x-x_i))$ for a nonzero smooth bump $\psi$
supported in $(1/4,3/4)^d$ with $\|\psi\|_\infty\le1$.
Set
\[
 f_\omega=\delta\sum_{i=1}^m\omega_i\psi_i,\qquad
 \omega\in\{-1,1\}^m,\qquad \delta=c\min(R,l^{-s}).
\]
Then $\|f_\omega\|_2=\delta\|\psi\|_2\le R$. Derivatives of
order $h$ are bounded by $C\delta l^h$ and the top seminorm
by $C\delta l^s$, including across supports separated by at least
$1/(2l)$. Thus $f_\omega\in\mathcal F(R)$ for small fixed $c$.

Take $l=\lceil n^{1/(2s+d)}\rceil$. Neighbors have sample KL
divergence $2n\delta^2\|\psi\|_2^2/(m\sigma^2)\le1/8$.
For any estimator $g$, decode by the signs of
$\langle g,\psi_i\rangle$, breaking ties arbitrarily. Orthogonality gives
\[
 Q_{f_\omega}(g)\ge \frac{\delta^2\|\psi\|_2^2}{m}
 \sum_i\mathbf1_{\{\widehat\omega_i\ne\omega_i\}}.
\]
Pair neighbors under uniform signs. Pinsker's inequality bounds
their total variation by $1/4$, giving average error at least $3/8$
per bit. Summing yields
a lower bound of order $\min(R^2,r_n)$.

\paragraph{Approximation lower bound.}
For $0<\epsilon<1/2$,
\[
 \log N(\epsilon,\mathcal L,\|\cdot\|_\infty)
 \le C\{u+1+\log(1/\epsilon)\}.
\]
For exact computation use~\eqref{pw:eq:sensitivity}. On grids,
Appendix~\ref{app:state} counts the coefficient arrays and transition
tables, giving respective bounds $O(b+1)$ and
$O(p+1+\log(1/\epsilon))$ including the readout mesh.
If $CA^T2^{-p}\le\epsilon/4$ for the stability constants there,
a mesh of step $c\epsilon A^{-T}$ for the saturated network
without flooring gives log size $O(T+1+\log(1/\epsilon))$.
Otherwise $p=O(T+1+\log(1/\epsilon))$ and the table bound suffices.
Take the smallest bound, choosing representatives in occupied cells.

In the bump family take $l=\lceil(C_2u)^{1/d}\rceil$.
For $R\le n^{-1/2}$ the constant targets already suffice.
Otherwise retain a word and delete its Hamming ball of radius
$\lfloor m/4\rfloor$ until no words remain.
Each has size at most $\exp\{m[-\frac14\log\frac14-\frac34\log\frac34]\}$,
so the retained set has size at least $\exp(c_0m)$ and pairwise
$L^2$ distances at least $\delta\|\psi\|_2$.
Put $\epsilon=\delta\|\psi\|_2/8$. For $R=\infty$,
$\log(1/\epsilon)\le C+s\log l$. For finite $R$ the additional
term is at most $\tfrac12\log n=O(u)$. Thus the log cover size
is $O(u+\log C_2)$, less than $c_0m$ for fixed $C_2$ large enough.
If all targets admitted loop approximants within $\epsilon$ in $L^2$,
two targets would lie within $2\epsilon$ of the same center,
contradicting their separation. This proves the lower bound
of order $\min(R^2,u^{-a})$ in this regime. Together the bounds
give both minimax claims since
\[
 \max\{n^{-1},\min(R^2,r_n),\min(R^2,u^{-a})\}
 \asymp n^{-1}+\min\{R^2,r_n+u^{-a}\}.
\]

\paragraph{Full least squares.}
Apply Lemma~\ref{pw:lem:upper} with~\eqref{pw:eq:approxinput}
and the entropy bound at $\epsilon=n^{-4}/2$. This gives the
upper bound in~\eqref{pw:eq:rn}. For $u<u_\star$,
$(u+\log(en))/n\lesssim r_n\le u^{-a}$, so the approximation
lower bound suffices.

Suppose $u\ge u_\star$ and $u=o(n)$. Take the largest power of two
$K\le u/2$ and the normalized tents of Lemma~\ref{lem:stationarybank}
on $[0,1]$. Then $K\asymp u$ and $K+\log_2K+1\le2K\le u$
eventually. At $f=0$ put $q_j=\sum_i\phi_j(X_i)^2$ and
$\mu=\pwE q_j=n/(12K)$. Since $\phi_j^4\le\phi_j^2/4$,
\[
 \pwE\frac1K\sum_j|q_j/\mu-1|
 \le \frac{\sqrt{\operatorname{Var}(q_1)}}{\mu}
 \le (4\mu)^{-1/2}=o(1).
\]
By $|\sqrt t-1|\le |t-1|$ for $t\ge0$, this gives
$\sum_j\sqrt{q_j}=(1+o_{\pwProb}(1))K\sqrt\mu$ and
$V=\sum_jq_j=(1+o_{\pwProb}(1))K\mu$, allowing empty cells.
Given the inputs, $S_j=\sum_i\varepsilon_i\phi_j(X_i)$ are independent
$N(0,\sigma^2q_j)$ variables, possibly degenerate. Hence
$S=\sum_j|S_j|$ has conditional mean
$\sigma\sqrt{2/\pi}\sum_j\sqrt{q_j}$ and variance at most
$\sigma^2V\le\sigma^2 n/4$. Since $K\to\infty$, Chebyshev's
inequality yields $S/(\sigma K\sqrt\mu)\to\sqrt{2/\pi}$ in probability.

Choose $A=\sigma\sqrt{2/\pi}/\sqrt\mu$ and take
$g=A\sum_j\operatorname{sign}(S_j)\phi_j$, with positive sign at zero.
Since $A\to0$, the readout and clipping bounds hold eventually. Thus
\[
 I_n(g)=\frac{2AS-A^2V}{n}
 =\left(\frac2\pi+o_{\pwProb}(1)\right)\frac{\sigma^2 K}{n}.
\]
The stationary bank uses readout weight $A/2$. On grids
$b,p\ge u\ge u_\star\gg\log(en)$, so Appendix~\ref{app:state}
bounds the uniform implementation error by
$C((K+1)2^{-p}+2^{-b})=O(n^{-3})$ for $A\le1$.
This changes the gain by $o_{\pwProb}(K/n)$.
Proposition~\ref{thm:transfermain} with $\rho_n=u$ gives
$Q_0(\widehat f_L)\gtrsim u/n$ with probability tending to one
for every full fit. Taking expectations and using~\eqref{pw:eq:metric}
completes the proof since $u^{-a}\le u/n$ in this regime.
\end{proof}

\paragraph{Affine least squares for the gain comparison.}\label{app:candidate-fitting}
For Theorem~\ref{thm:gainrule} use the empirical minimizer over
$\Theta_{\rm aff}$, the coefficient box $[-M,M]^{d+1}$ intersected
with the constraints $|a(x)|\le H$ at the cube's vertices.
This compact convex set contains all admissible affine truths.
Let $Z=(1,X^\top)^\top$, $\lambda=\lambda_{\min}(\pwE ZZ^\top)>0$
and $\Delta$ be the coefficient error. Entrywise Hoeffding bounds
in fixed dimension give $\pwPn(ZZ^\top)\succeq(\lambda/2)I$ except
with exponentially small probability. On this event optimality gives
\[
 (\lambda/2)\|\Delta\|^2\le\pwPn(Z^\top\Delta)^2
 \le 2\|\Delta\|\,\|\pwPn(\varepsilon Z)\|.
\]
Since $\pwE\|\pwPn(\varepsilon Z)\|^2=\sigma^2\pwE\|Z\|^2/n$
and $\Delta$ is bounded, $\pwE\|\widehat a-f\|_\infty^2=O(1/n)$.
\paragraph{Reallocating a fixed number of weight bits.}\label{app:reallocate}
Let $w$ be a fixed number of bits sufficient for sign and integer
part. Include all positive shapes $(q,r,t)$ and common fractional
lengths $b'\ge0$ with $(w+b')D_U(q,r,t)\le S$ in $\mathcal V_S$.
Take $S\ge(w+1)D_L$, $T\ge S$ and charge $p\ge S$ separately.
Shape and word length need only $O(\log S)$ additional bits.
At fixed loop widths $b=\lfloor S/D_L\rfloor-w\asymp S$
and $u=b$, so Theorem~\ref{thm:smooth-risk} gives the loop bounds.

\noindent\textbf{Smooth targets.}
The minimax risk for $\mathcal V_S$ is also of order $r_n+S^{-a}$.
Indeed, use the registers of Lemma~\ref{lem:multicode} but start
with an empty program stack. Load the stream in reverse, one layer
per bit $e$, changing only the stack coordinate by
\[
 z\gets z-\tfrac34(z)_++(1+2e)/4 .
\]
This pushes $e$ exactly on $[0,1]$ using two fractional weight bits
and two fractional state bits per symbol. Keep the inputs and control
fixed while loading. Then use separate copies
of the fixed block, padding with identity layers if needed.
All remaining coefficients are fixed dyadics. Thus a constant $b'$
suffices and $O(m)$ layers of fixed width cost $O(m)$ bits,
counting every repeated entry. For $m\le cS$ with $c$ small,
the array fits and $p\ge S$ covers every register.
Every admissible untied shape uses $O(S)$ dense multiplications
per input, while the fixed-width loop uses $\Theta(T)$.

For the moment estimator take $m\asymp\min(S,u_\star)$ and for
deterministic approximation take $m\asymp S$, using zero below
the construction threshold. Counting shapes, precisions and arrays
gives $|\mathcal V_S|\le(S+1)^4 2^S$. Thus the preceding sampling
and packing bounds give the matching minimax lower bound, and
Lemma~\ref{lem:finitebits} bounds the worst-case risk of full fits
by $O(S^{-a}+S/n)$. At balance $S^{-a}\asymp S/n\asymp r_n$.

\begin{proof}[Proof of Proposition~\ref{prop:equalbits}]
It remains to lower bound the affine risks. At $S\asymp u_\star$,
$u\asymp S$, $u\log(en)=o(n)$ and $b,p\gg\log(en)$, so
Theorem~\ref{thm:state} gives $R_L(f)\asymp_f S/n$.

For the untied class take the largest power of two $K\le cS$
for sufficiently small $c>0$. Use the interval $I$, coordinate
$k$ and signs of Lemma~\ref{pw:lem:largegain}, including the inward
choice at a boundary constant. Its score calculation applies since
$K\log(en)=o(n)$. With $v$ and $A_n$ from~\eqref{pw:eq:amp},
choose a power of two $A\in[A_n/2,A_n]$. Concavity and $I_n(0)=0$
give, with probability tending to one,
\[
 I_n\big((A/A_n)v\big)\ge (A/A_n)I_n(v)\gtrsim K/n .
\]

To implement this candidate, write $I=[a_0,a_0+\ell]$ and
$h=\ell/K$. Preserve the stored input, set
$z=Q_p(x_k)-a_0$, form $h$ by halving one, and start $w_0=0$.
Layer $j$ performs the simultaneous updates
\[
 w_j=w_{j-1}+\omega_j\{z_+-2(z-h/2)_++(z-h)_+\},
 \qquad z\gets z-h .
\]
Since $a_0$ and $h/2$ lie on the state grid and $z$ moves by $h$,
these updates are exact. Doubling $w_K$
$\log_2(K/\ell)$ times gives the normalized signed sum at the
stored input, of magnitude at most $1/2$. Halve it $\log_2(1/A)$
times. All registers stay in $[-1,1]$.

For the affine part choose a fixed power of two $B_0>2(d+1)H+2$
with $M\ge B_0$. Truncate the coefficients of $f/B_0$ to
$\lceil5\log_2 n\rceil$ fractional bits. For each coefficient,
read its signed bits $e_i$ from least to most significant, updating
initially zero registers in parallel by $y_i\gets(y_i+e_i Q_p(x_i))/2$, with $x_0=1$. Read out $B_0\sum_i y_i$ plus the
scaled tent sum and clip. Affine increments use pairs of ReLUs.
The tent slopes, contracting halvings and coefficient truncation
bound the uniform error by
$O((K+\log n)2^{-p}+n^{-5})=O(n^{-4})$.
There are $O(K+\log n)$ layers of constant width and word length,
so the entire network fits in $S$ bits for small $c$.
Since $\pwPn|Y|=O_{\pwProb}(1)$, the gain changes by $O_{\pwProb}(n^{-4})$. Apply
Proposition~\ref{thm:transfermain} with $\rho_n=S$ and the above
cardinality bound, then take expectations and use~\eqref{pw:eq:metric}.
\end{proof}

\section{Proofs of the Affine Risk Bounds}\label{app:affine-proofs}
The affine comparison uses the complete fitted classes and is independent
of the smooth approximation input.

\subsection{From empirical gain to population risk}\label{pw:sec:mgf}
Combining a Gaussian exponential moment with a finite cover bounds the training gain uniformly over predictors with small population error. If the class attains a larger gain, every approximate least squares fit must incur a corresponding prediction error.

\begin{pwproposition}[From full-class gain to population error]\label{thm:transfermain}
Let deterministic classes $\mathcal G_n$ have outputs in $[-H,H]$, and suppose $|f|\le H$. For $\log(en)\le \rho_n=o(n)$, assume
\[
 \log N(n^{-4}/2,\mathcal G_n,\|\cdot\|_\infty)\le A \rho_n
\]
and $\sup_{g\in\mathcal G_n}I_n(g-f)\ge b \rho_n/n$ with probability tending to one, for fixed $A<\infty,b>0$. There is $c>0$ such that every full-class approximate MLE satisfies
\[
 \Pr_f\{\|\widehat f_n-f\|_2^2\ge c \rho_n/n\}\longrightarrow1.
\]
\end{pwproposition}
\begin{pwlemma}[Exponential moment of a deterministic candidate's gain]\label{pw:lem:mgf}
If $u$ is deterministic, $|u|\le K_0$ for $K_0>0$, and $\pwE_Xu(X)^2\le r$, then, for each fixed $\lambda>0$,
\begin{align}
\pwE_f\exp\{\lambda n I_n(u)\}
&=\left[\pwE_X\exp\{(2\sigma^2\lambda^2-\lambda)u(X)^2\}\right]^n,\label{pw:eq:mgfid}\\
\pwE_f\exp\{\lambda n I_n(u)\}&\le \exp\{nr J_\lambda\},\label{pw:eq:mgfbnd}\\
J_\lambda&=\frac{\exp\{(2\sigma^2\lambda^2-\lambda)_+K_0^2\}-1}{K_0^2}.
\end{align}
\end{pwlemma}
\begin{proof}
Conditionally on $X$, the Gaussian moment of $2\lambda\varepsilon u(X)$ is $\exp\{2\sigma^2\lambda^2u(X)^2\}$. Multiplying by $\exp\{-\lambda u(X)^2\}$ and using independence gives \eqref{pw:eq:mgfid}. For $a\ge0$ and $0\le t\le K_0^2$, convexity gives
\[
e^{at}\le1+\frac{t}{K_0^2}(e^{aK_0^2}-1).
\]
Apply this with $a=(2\sigma^2\lambda^2-\lambda)_+$, average, and use $1+x\le e^x$.
\end{proof}

\begin{proof}[Proof of Proposition~\ref{thm:transfermain}]
Set $\delta=n^{-4}$. Choose one member from each occupied
$\delta/2$-ball to obtain an internal $\delta$-net $\mathcal V$
of $\mathcal G_n-f$ with $\log|\mathcal V|\le A\rho_n$.
For fixed $\lambda>\sigma^{-2}$, Lemma~\ref{pw:lem:mgf} with
$K_0=2H$ gives
\[
 \pwE_f\exp\{n[\lambda I_n(v)-J_\lambda\|v\|_2^2]\}\le1
 \qquad(v\in\mathcal V).
\]
For $x>0$, Markov's inequality and a union bound imply that with probability
at least $1-e^{-x}$, every $g\in\mathcal G_n$ satisfies
\[
 \lambda I_n(g-f)\le J_\lambda Q_f(g)+
 \frac{\log|\mathcal V|+x}{n}
 +\delta\{2\lambda(\pwPn|Y|+H)+4HJ_\lambda\}.
\]
Indeed, replacing a function by its net representative changes
$L_n$ by at most $2\delta(\pwPn|Y|+H)$ and $Q_f$ by at most
$4H\delta$. Take $x=\rho_n$ and choose $\lambda$ so that
$\lambda b>A+2$. Since $\pwPn|Y|=O_{\pwProb}(1)$ and
$\rho_n\to\infty$, the mesh term plus $\lambda\kappa/n$
is at most $\rho_n/(2n)$ with probability tending to one.
On its intersection with the gain and net events, every full
fit satisfies
\[
 J_\lambda Q_f(\widehat f_n)
 \ge (\lambda b-A-1)\rho_n/n-\rho_n/(2n)
      \ge \rho_n/(2n).
\]
\end{proof}

\subsection{The explicit shared sign bank}\label{pw:sec:bank}
For $T\ge8$, set
\begin{equation}\label{pw:eq:K}
L=\lceil\log_2T\rceil,\qquad K=T-L,\qquad T/2\le K\le T,
\qquad 2^L/K\le4.
\end{equation}
Fix a coordinate $k$, an interval $I=[a_0,a_0+\ell]\subset[0,1]$ with $\ell>0$, and let $h=\ell/K$. Define
\[
\psi_{a,h}(t)=\pwrelu(t-a)-2\pwrelu(t-a-h/2)+\pwrelu(t-a-h),
\qquad \phi_j(x)=\frac K\ell\psi_{a_0+(j-1)h,h}(x_k).
\]
The supports of the $\phi_j$ are disjoint except for zero-valued endpoints, and
\begin{equation}\label{pw:eq:phinorm}
0\le\phi_j\le\tfrac12,\quad
\pwnorm{\phi_j}_2^2=\frac{\ell}{12K},\quad
\pwnorm{\textstyle\sum_j\omega_j\phi_j}_2^2=\frac\ell{12}
\quad(\omega_j\in\{-1,1\}).
\end{equation}

\begin{pwlemma}[Exact shared-block tent bank]\label{pw:lem:bank}
For each binary word $b_1\cdots b_K$ there is a loop realization, using exactly $T$ repetitions of one residual block, whose accumulator at time $T$ is
\begin{equation}\label{pw:eq:bankout}
v_T(x)=2^L\sum_{j=1}^K(2b_j-1)\psi_{a_0+(j-1)h,h}(x_k).
\end{equation}
It uses $q_0=d+5$ state coordinates and $r_0=17$ hidden units, with all block coefficients bounded in absolute value by two. Replacing selected fixed output coefficients gives the positive-only variant with $b_j$ in place of $2b_j-1$. The input coordinates are preserved. The full dense parameter count of the minimal architecture is
\begin{equation}\label{pw:eq:bankbudget}
D_L(d+5,17)=d^2+42d+203.
\end{equation}
For any larger original dimensions, zero padding embeds the construction; all padded slots still count toward $D_L(q,r)$.
\end{pwlemma}
\begin{proof}
Use state $z=(x,p,c,b,e,v)$, where $p$ is the current interval's left endpoint, $c$ is the remaining guarded code, $b$ the current bit, and $e$ an active flag. Initialize
\[
p_0=a_0,\quad c_0=\sum_{j=1}^{K-1}(2b_{j+1}+1)4^{-j},\quad
b_0=b_1,\quad e_0=1,\quad v_0=0.
\]
These are affine-encoder biases in $[0,1]$. Empty code is zero. On legal finite guarded codes, define
\[
E(c)=\chi(4c),\qquad D(c)=\chi(4c-2),\qquad
\chi(t)=\pwrelu(t)-\pwrelu(t-1).
\]
Then $E(c)$ indicates nonemptiness, $D(c)$ is the first bit (zero for empty code), and
$4c-E(c)-2D(c)$ is the remaining code.

The following hidden features realize the update in one layer. Put $t=x_k-p$, and, for $j=0,1,2$, let
\begin{align*}
u_{1+j}&=\pwrelu(t+b-1-jh/2),&
u_{4+j}&=\pwrelu(t+e-b-1-jh/2).
\end{align*}
The remaining features are
\begin{align*}
u_7&=\pwrelu(2c),&u_8&=\pwrelu(2c-1/2),\\
u_9&=\pwrelu(2c-1),&u_{10}&=\pwrelu(2c-3/2),\\
u_{11}&=\pwrelu(2c-1),&u_{12}&=\pwrelu(2c-3/2),\\
u_{13}&=\pwrelu(3c/2),&u_{14}&=\pwrelu(b),\\
u_{15}&=\pwrelu(e),&u_{16}&=\pwrelu(v-2e),\\
u_{17}&=\pwrelu(-v-2e).&&
\end{align*}
The residual increments are
\begin{align}
\Delta x&=0,\qquad \Delta p=h,\label{pw:eq:inc1}\\
\Delta c&=-2u_7+2u_8-2u_9+2u_{10}-2u_{11}+2u_{12}+2u_{13},\\
\Delta b&=2u_9-2u_{10}-u_{14},\\
\Delta e&=2u_7-2u_8-u_{15},\\
\Delta v&=u_1-2u_2+u_3-u_4+2u_5-u_6+u_{16}-u_{17}.\label{pw:eq:incv}
\end{align}
Every input, output, and bias coefficient displayed here is at most two in absolute value. Duplicating $u_9,u_{10}$ as $u_{11},u_{12}$ avoids coefficients of magnitude four. On legal states the code/flag updates are exactly
\[
c'=4c-E(c)-2D(c),\qquad b'=D(c),\qquad e'=E(c).
\]
Since $p\ge0$ and $x_k\le1$, an inactive tent gate has argument at most zero. While $e=1$, the first six features add the current signed tent. All other signs are still in the guarded code. After the $K$th update, $(c,b,e)=(0,0,0)$, and the two tent gates cancel (both vanish in the positive-only variant). The last two features satisfy
\[
u_{16}-u_{17}=0\quad(e=1,\ |v|\le2),\qquad
u_{16}-u_{17}=v\quad(e=0).
\]
Thus the first $K$ iterations scan and accumulate the tents, and the last $L$ iterations double the accumulator. During scanning, disjoint supports give $|v|\le h/2$. Throughout doubling,
\[
|v|\le 2^Lh/2\le2\ell\le2.
\]
The gates are therefore valid on every legal trajectory. This proves \eqref{pw:eq:bankout}. In the positive-only mode, set the output coefficients of $u_4,u_5,u_6$ to zero, leaving every dense slot in place. The same proof applies. The dense count follows by substitution.
\end{proof}

The affine readout with accumulator coefficient
\begin{equation}\label{pw:eq:readout}
\gamma= A\frac{K}{2^L\ell}
\end{equation}
then yields
\[
\pwclip_H\left\{f(x)+A\sum_{j=1}^K\omega_j\phi_j(x)\right\}.
\]
For fixed $I$ and $A\to0$, the readout coefficient lies in $[-M,M]$ eventually. The $K$ sign choices use an encoder bias with $2(K-1)$ fractional bits and one initial bit; these are included in the parameter-storage budget.

\begin{pwremark}[Role of the constructive subset]
The construction lies inside the complete fitted parameter box and supplies an empirical-gain lower bound. The loop reads the signs by bit extraction \citep{yarotsky2018,siegel2023}.
The next argument translates the training gain into a population risk bound for every full fit.
\end{pwremark}

\subsection{Empirical gains of the sign bank and moving tent}\label{pw:sec:gain}
For $u=g-f$, define the empirical improvement in squared loss by
\begin{equation}\label{pw:eq:contrast}
I_n(u)=2\pwPn(\varepsilon u)-\pwPn u^2.
\end{equation}
The full Gaussian MLE maximizes this improvement, up to its allowed tolerance.

\begin{pwlemma}[A region with admissible affine perturbations]\label{pw:lem:margin}
For each admissible affine $f$, there is a coordinate $k$ and fixed interval $I$ of positive length on which sufficiently small two-sided signed-tent perturbations do not activate clipping, unless $f$ is a boundary constant. If $f\equiv H$ or $f\equiv-H$, small one-sided perturbations toward the interior are admissible.
\end{pwlemma}
\begin{proof}
Write $f(x)=\beta_0+\beta^\top x$. If $\beta_k\ne0$, varying
$x_k$ alone shows that $H-|f(x)|\ge|\beta_k|/4$ on
$x_k\in[1/4,3/4]$. For constants use $[0,1]$, with margin
$H-|f|$ in the interior and inward sign $-\operatorname{sign}(f)$
at the boundary.
\end{proof}

\begin{pwlemma}[Many simultaneous sign choices force a linear-in-horizon gain]\label{pw:lem:largegain}
Let $T_n\to\infty$ with $T_n\log(en)=o(n)$.
For $q\ge d+5$, $r\ge17$, $M\ge\max\{2,H\}$ and $B\ge D_L(q,r)$,
at every fixed admissible affine $f$,
\begin{equation}\label{pw:eq:largegain}
\pwProb_f\left\{\sup_{g\in\pwLL_n}I_n(g-f)\ge\frac{\sigma^2T_n}{200n}\right\}\longrightarrow1.
\end{equation}
\end{pwlemma}
\begin{proof}
Use $I=[1/4,3/4]$ for nonconstant $f$ and $I=[0,1]$ otherwise,
as in Lemma~\ref{pw:lem:margin}. Take the $K$ tents of
Lemma~\ref{pw:lem:bank} with $\ell=|I|$. Since
$0\le\phi_j^2\le1/4$ and $\pwE\phi_j^2=\ell/(12K)$, Bernstein's
inequality gives, except on an event of probability at most
$2K e^{-c n\ell/K}=o(1)$ since $K\log(en)=o(n)$,
\begin{equation}\label{pw:eq:qevent}
 \frac{n\ell}{24K}\le q_j:=\sum_i\phi_j(X_i)^2\le\frac{n\ell}{6K}
 \qquad(1\le j\le K).
\end{equation}
Conditionally on such inputs the scores
$Z_j=\sum_i\varepsilon_i\phi_j(X_i)/(\sigma\sqrt{q_j})$
are independent standard normals by disjointness. Put
\begin{equation}\label{pw:eq:amp}
 A_n=\frac\sigma4\sqrt{\frac{K}{n\ell}},\qquad
 v=A_n\sum_j\omega_j\phi_j .
\end{equation}
Take $\omega_j=\operatorname{sign}(Z_j)$ in the two-sided case.
At a boundary constant take $\omega_j=\tau\mathbf1_{\{\tau Z_j>0\}}$
with inward sign $\tau$. Lemma~\ref{pw:lem:bank} and
\eqref{pw:eq:readout} realize $f+v$ for all large $n$ since
$A_n\to0$. In either case $\omega_j Z_j\ge0$ with conditional
mean at least $1/\sqrt{2\pi}>1/4$. By the law of large numbers,
$\sum_j\omega_jZ_j\ge K/4$ with probability tending to one.
On these events,
\begin{align*}
 I_n(v)&=\frac{2A_n\sigma}{n}\sum_j\sqrt{q_j}\,\omega_jZ_j
             -\frac{A_n^2}{n}\sum_j q_j\omega_j^2\\
 &\ge \left(\frac1{8\sqrt{24}}-\frac1{96}\right)
       \frac{\sigma^2K}{n}\ge\frac{\sigma^2T_n}{200n},
\end{align*}
as $K\ge T_n/2$. Also $\pwPn v^2\le\sigma^2K/(96n)$.
\end{proof}

For the two-sided choice, \eqref{pw:eq:phinorm} gives
$\|v\|_2^2=A_n^2\ell/12=\sigma^2K/(192n)$.
\paragraph{The logarithmic gain and the untied benchmark.}\label{pw:sec:untied}
A single moving tent supplies the remaining logarithmic gain, both for the fixed untied union and for small loop horizons.

\begin{pwlemma}[One moving tent gives a logarithmic gain]\label{pw:lem:loggain}
At a fixed admissible affine $f$, suppose a class contains
$f+\tau\gamma\psi_{a,h}(x_k)$ for every $[a,a+h]\subset I$ with
$h>0$ and $0\le\gamma\le\gamma_0$. Here $k$, the interval $I$
of positive length, $\tau\in\{-1,1\}$ and $\gamma_0>0$ are fixed.
Then for some $c_f>0$,
\[
\pwProb_f\left\{\sup_g I_n(g-f)\ge c_f\sigma^2\frac{\log(en)}n\right\}\longrightarrow1.
\]
For $M\ge\max\{2,H\}$ such a family exists in the untied union
if $B\ge d^2+10d+13$ and in every real loop class with
$q\ge d+1$, $r\ge3$ and integer $T\ge1$.
\end{pwlemma}
\begin{proof}
For the network claim choose $k,I,\tau$ by Lemma~\ref{pw:lem:margin}
and $\gamma_0\le1$ small enough to avoid clipping. Preserve $x$
and add $\psi_{a,h}(x_k)$ to an initially zero accumulator at each
step using three ReLUs. Read it with weight $\tau\gamma/T$.
At $T=1$ this costs $D_U(d+1,3,1)=d^2+10d+13$ slots.

For the gain, restrict $I$ to a dyadic subinterval if necessary.
Partition $I$ into $m\asymp n^{1/4}$ cells of width $h=|I|/m$
with $m$ a power of two. For the unnormalized tents $\psi_j$,
$\pwE\psi_j^2=h^3/12$. Bernstein's inequality applied to
$\psi_j^2/h^2$ gives $q_j=\sum_i\psi_j(X_i)^2\asymp nh^3$
simultaneously except with probability $O(me^{-cnh})=o(1)$.
Conditionally on such inputs the scores
$Z_j=\tau\sum_i\varepsilon_i\psi_j(X_i)/(\sigma\sqrt{q_j})$
are independent standard normals. Gaussian tails give
$\max_j Z_j\ge\sqrt{\log m}$ with probability tending to one
and $\max_j|Z_j|=O_{\pwProb}(\sqrt{\log m})$. Hence the amplitudes
$\gamma_j=\sigma(Z_j)_+/\sqrt{q_j}$ are uniformly
$O_{\pwProb}(n^{-1/8}\sqrt{\log n})$ and thus admissible with
high probability. On these events,
\[
 \max_j I_n(\tau\gamma_j\psi_j)
 =\frac{\sigma^2}n\max_j(Z_j)_+^2
 \gtrsim\frac{\sigma^2\log(en)}n .\qedhere
\]
\end{proof}

\begin{pwproposition}[Fixed-budget full untied MLE]\label{pw:prop:untied}
For fixed $B\ge d^2+10d+13$ and $M\ge\max\{2,H\}$, every approximate MLE on the complete $\pwU_B$ satisfies
\begin{equation}\label{pw:eq:untiedrate}
\pwE_fQ_f(\widehat f_U)\asymp_f\frac{\log(en)}n,
\qquad R_U(f)\asymp_f\frac{\log(en)}n
\end{equation}
at every admissible affine truth.
\end{pwproposition}
\begin{proof}
Apply Lemmas~\ref{pw:lem:geometry} and~\ref{pw:lem:upper} with
$\rho_n=\log(en)$, using the zero-amplitude realization in
Lemma~\ref{pw:lem:loggain}. The same lemma and
Proposition~\ref{thm:transfermain} give the lower bound with
probability tending to one. Take expectations and apply~\eqref{pw:eq:metric}.
\end{proof}

\subsection{Completion of the affine-boundary theorem}\label{pw:sec:affineproof}
\begin{proof}[Proof of Theorem~\ref{pw:thm:main}]
Proposition~\ref{pw:prop:untied} gives the untied bounds. For
the loop let $\rho_n=T_n+\log(en)$. Zero residual updates and
an affine readout realize $f$. The intercept and slopes are bounded
by $H$, using the H\"older condition on unit edges when $s\le1$.
Lemmas~\ref{pw:lem:sensitivity} and~\ref{pw:lem:upper} therefore give
$\pwE_f Q_f(\widehat f_L)\lesssim\rho_n/n$.

If $T_n\ge\log(en)$, Lemma~\ref{pw:lem:largegain} applies along
this subsequence and $T_n\ge\rho_n/2$. Otherwise
Lemma~\ref{pw:lem:loggain} applies and $\log(en)>\rho_n/2$.
Thus for some $b_f>0$,
\[
 \pwProb_f\!\left\{\sup_{g\in\pwLL_n}I_n(g-f)\ge b_f\rho_n/n\right\}
 \longrightarrow1.
\]
Since $\rho_n=o(n)$, Lemma~\ref{pw:lem:sensitivity} and
Proposition~\ref{thm:transfermain} yield the matching lower bound
with probability tending to one. Take expectations and
apply~\eqref{pw:eq:metric}.
\end{proof}

\needspace{11\baselineskip}
\subsection{Training gain and attainable risk}\label{app:gainproof}
Let $\widehat a$ minimize $L_n$ over $\Theta_{\rm aff}$ in
Appendix~\ref{app:candidate-fitting}, breaking ties by minimum
Euclidean coefficient norm. Since $f\in\Theta_{\rm aff}$,
\[
 G_n(g)=L_n(\widehat a)-L_n(g)\le L_n(f)-L_n(g)=I_n(g-f).
\]
For a deterministic internal uniform $\delta$-net of size $N$, put
$D_n=2\delta(\pwPn|Y|+H)$. The net inequality in the proof of
Proposition~\ref{thm:transfermain} gives, for $\lambda>\sigma^{-2}$
and $x>0$, with probability at least $1-e^{-x}$ simultaneously for all $g$,
\begin{equation}\label{eq:observed-gain}
 Q_f(g)\ge
 \frac{\lambda\{G_n(g)-D_n\}-(\log N+x)/n}{J_\lambda}
 -4H\delta ,
\end{equation}
where $J_\lambda$ is as in Lemma~\ref{pw:lem:mgf} with $K_0=2H$.

\begin{proof}[Proof of Theorem~\ref{thm:gainrule}]
In all three models $K\asymp u$, where $u=T$ in the real model.
Hence $K/\log(en)\to\infty$ by hypothesis and $K\log(en)=o(n)$.

\paragraph{Uniform risk bounds.}
Take $\delta=n^{-4}$. Lemma~\ref{pw:lem:sensitivity} and
Appendices~\ref{app:precisionlaw}--\ref{app:state} give internal nets
with $\log N\le C K$. By the left inequality in~\eqref{pw:eq:twosidedcontrast},
with probability at least $1-e^{-x}$, simultaneously for all loop predictors,
\[
 \tfrac38 Q_f(g)+G_n(g)
 \le C'(K+x)/n+D_n+2H\delta .
\]
Indeed, passing from a center to $g$ costs at most $D_n$ in loss and
$4H\delta$ in squared risk. Taking $x=K$ here and in~\eqref{eq:observed-gain},
with $\lambda c\sigma^2>C+2$ and $\lambda>\sigma^{-2}$, gives
$Q_f(g)\asymp K/n$ uniformly on $\{g:G_n(g)\ge c\sigma^2 K/n\}$
with probability tending to one, since $\pwE D_n=O(\delta)$.
For untied fits with $G_n(g)\ge0$, the smaller cover gives
$Q_f(g)\lesssim\log(en)/n$ by taking $x=\log(en)$.

\paragraph{Nonlinear component.}
Write $g-f=v+\ell$ with $v=g-\Pi g$ and $\ell=\Pi g-f$.
By orthogonality $\|v\|_2^2+\|\ell\|_2^2=Q_f(g)$.
Let $e$ collect a fixed $L^2$-orthonormal basis of affine functions. Then
$\|\pwPn(\varepsilon e)\|=O_{\pwProb}(n^{-1/2})$. Thus, uniformly
over the threshold set,
\[
 2\pwPn(\varepsilon v)
 \ge G_n(g)-2\|\ell\|_2\,\|\pwPn(\varepsilon e)\|
 \ge c\sigma^2 K/(2n)
\]
with probability tending to one, since $\sqrt K/n=o(K/n)$.

The affine basis is bounded, so $I-\Pi$ maps the net to an
$O(\delta)$-net for $v$ with fixed envelope $B_0$. For each projected
center $w$, Gaussian integration and convexity give
\[
 \log\pwE e^{2\lambda\varepsilon w(X)}
 \le J'_\lambda\|w\|_2^2,\qquad
 J'_\lambda=B_0^{-2}\{\exp(2\sigma^2\lambda^2B_0^2)-1\}.
\]
Markov's inequality and a union bound give, except with probability
$e^{-K}$, simultaneously for all $v$,
\[
 2\lambda\pwPn(\varepsilon v)
 \le J'_\lambda\|v\|_2^2+(C+1)K/n+
 O_\lambda(\delta)(1+\pwPn|\varepsilon|).
\]
Choosing $\lambda c\sigma^2/2>C+2$ yields $\|v\|_2^2\gtrsim K/n$.
The upper bound follows from orthogonality.

\paragraph{Attaining the gain.}
Use the $K$ normalized tents on $[0,1]$ in the first coordinate. Set
\[
 S_j=\sum_i(Y_i-\widehat a(X_i))\phi_j(X_i),\qquad
 q_j=\sum_i\phi_j(X_i)^2,\qquad
 S=\sum_j|S_j|,\quad V=\sum_j q_j,\quad
 W=\sum_j\operatorname{sign}(S_j)\phi_j ,
\]
taking $\operatorname{sign}(0)=1$. Let
$A=\min\{S/V,1,2(H-\|\widehat a\|_\infty)\}$ if $V>0$ and $A=0$
otherwise. For $0\le z\le1$, disjointness and~\eqref{pw:eq:phinorm} give
\[
 g_z=\widehat a+zAW,\qquad
 G_n(g_z)=\frac{2zAS-z^2A^2V}{n},\qquad \|W\|_2^2=1/12 .
\]
In particular, $\|g_z\|_\infty\le H$ and $G_n(g_1)\ge0$ on every sample.

By Bernstein's inequality,
$\Pr\{\max_j|12Kq_j/n-1|>\eta\}\le 2K\exp(-c_\eta n/K)=o(1)$
for each fixed $\eta>0$. Given the design with all $q_j>0$,
$Z_j=\sum_i\varepsilon_i\phi_j(X_i)/(\sigma\sqrt{q_j})$ are independent
standard normals. Since $\sum_j\phi_j\le1/2$, Appendix~\ref{app:candidate-fitting} gives
\[
 \left|S-\sigma\sum_j\sqrt{q_j}|Z_j|\right|
 \le \tfrac n2\|\widehat a-f\|_\infty
 =O_{\pwProb}(\sqrt n)=o_{\pwProb}(\sqrt{nK}).
\]
Hence $V/n\to1/12$ and $S/(\sigma\sqrt{nK/12})\to\sqrt{2/\pi}$
in probability by the law of large numbers. Since $\|f\|_\infty<H$ and
$S/V=O_{\pwProb}(\sqrt{K/n})$, the cap is inactive with probability tending to one.
On this event, uniformly in $z$,
\[
 G_n(g_z)=(2z-z^2)S^2/(nV),\qquad
 \left|\sqrt{Q_f(g_z)}-zS/(\sqrt{12}V)\right|
 \le\|\widehat a-f\|_2=O_{\pwProb}(n^{-1/2}).
\]

\paragraph{Implementation.}
Compute the scores on the original observations. In the real model
Lemma~\ref{pw:lem:bank} implements $h_z=g_z$ with readout weight
$zAK/2^{\lceil\log_2T\rceil}$. On grids $K+\log_2 K+1\le2K\le u$
for large $n$. Use Lemma~\ref{lem:stationarybank} with weight $zA/2$,
round the affine coefficients and this weight toward zero, and clip
the output. For the resulting $h_z$, Appendix~\ref{app:state} and
the $K$-Lipschitz bound on every signed sum give
\[
 \sup_{0\le z\le1}\|h_z-g_z\|_\infty
 \le C\{2^{-b}+(K+1)2^{-p}\}=O(n^{-3}),
\]
omitting the state term for exact states. Thus $G_n$ and $Q_f$
change by at most $\Delta_n=C_1n^{-3}(1+\pwPn|Y|)$. Uniformly in $z$,
\begin{equation}\label{eq:curve}
 \frac{n}{\sigma^2 K}\big(G_n(h_z),Q_f(h_z)\big)
 =\frac2\pi(2z-z^2,z^2)+o_{\pwProb}(1)
 \qquad(0\le z\le1).
\end{equation}
For each fixed $0<c<2/\pi$, it follows that
$\Pr_f\{G_n(h_1)\ge c\sigma^2 K/n\}\to1$.

\paragraph{Selection by training loss.}
Let $\widetilde g$ minimize $L_n$ between $h_1$ and any proposed loop.
Then $G_n(\widetilde g)\ge G_n(h_1)\ge-\Delta_n$. Integrating the
uniform upper tail in $x$ after subtracting $D_n+\Delta_n$ gives
\[
 \tfrac38\pwE_f Q_f(\widetilde g)
 \le C'(K+1)/n+2H\delta+\pwE_f(D_n+\Delta_n)=O(K/n).
\]
The threshold implication and~\eqref{eq:curve} give the matching
lower bound. Apply~\eqref{pw:eq:metric} for Hellinger risk.
\end{proof}

\paragraph{Minimum risk within the sign bank.}
Before rounding, hold the pilot fixed and vary the signs and nonnegative amplitude
$a$ within the same cap. Gain is at most $(2aS-a^2V)/n$.
When $A=S/V>0$, a fraction $\rho\in[0,1]$ of the optimal gain
requires $a\ge(1-\sqrt{1-\rho})S/V$. The aligned signs attain equality.
Since $\sqrt{Q_f}\ge a/\sqrt{12}-\|\widehat a-f\|_2$, the minimum risk
in units of $\sigma^2 K/n$ converges in probability to
$(2/\pi)(1-\sqrt{1-\rho})^2$. The corresponding rounded fits have
the same limiting curve by~\eqref{eq:curve}.

\paragraph{Remaining training gain.}
The uniform upper bound and~\eqref{eq:curve} give
$\sup_g G_n(g)\asymp K/n$ over the loop class with probability tending
to one. If $Q_f(g)=o_{\pwProb}(K/n)$, the threshold implication for
each fixed $c>0$ gives $(G_n(g))_+=o_{\pwProb}(K/n)$. Hence
$L_n(g)-\inf_h L_n(h)\ge(2/\pi-o_{\pwProb}(1))\sigma^2 K/n$.
\section{Coefficient Precision and Bit Storage}\label{app:precision}
\subsection{Proof of the matching horizon--precision law}\label{app:precisionlaw}
\begin{pwtheorem}[Affine risk at intermediate precision]\label{thm:precisionlaw}
Fix $s>0$. Suppose $q\ge d+7$, $r\ge22$, $M\ge\max\{2,H\}$, and $B\ge D_L(q,r)$. Fit the complete $b_n$-fractional-bit grids in the original coefficient boxes, where, for a sufficiently large constant $C_0$,
\[
 \begin{gathered}
 b_n\ge4\lceil\log_2(en)\rceil+C_0,\\
 \min\{T_n,b_n\}\log(en)=o(n).
 \end{gathered}
\]
For each fixed $f\in\mathcal H_d^s(H)\cap\pwAff$, the grid MLEs satisfy
\begin{equation}\label{eq:precisionlaw}
 \begin{split}
 R_{U,n}^{(b_n)}(f)&\asymp_f\log(en)/n,\\
 R_{L,n}^{(b_n)}(f)&\asymp_f
       \{\min(T_n,b_n)+\log(en)\}/n.
 \end{split}
\end{equation}
The public horizon may exceed the encoded payload length.
\end{pwtheorem}

The following construction stops doubling after normalization,
so the readout remains fixed at every longer horizon.
\begin{pwlemma}[A stationary-output sign bank]\label{lem:stationarybank}
Let $K\ge8$ be a power of two, $L=\log_2K$, and $T\ge K+L+1$. On either $I=[0,1]$ or $I=[1/4,3/4]$, use the $K$ disjoint normalized tents in Appendix~\ref{pw:sec:bank}. Every signed or positive-only bank can be realized by $T$ repeats of a block with state width $d+7$, hidden width $22$, and block coefficients bounded by two. Its accumulator satisfies
\[
 v_t(x)=2^{L+1}\sum_{j=1}^K\omega_j\psi_j(x_k)
       =2\ell\sum_{j=1}^K\omega_j\phi_j(x),
 \qquad t\ge K+L+1.
\]
Every block coefficient, code bias, and clock bias is dyadic with at most $2K$ fractional bits. The affine background and scalar output amplitude are specified separately. The full dense count is $d^2+54d+352$.
\end{pwlemma}
\begin{proof}
Use the original state $(x,p,c,b,e,v)$ and append two registers $(w,\nu)$. Initialize the original code and current bit exactly as before, with $w_0=2^{-L}$ and $\nu_0=1$. Keep hidden features $u_1,\ldots,u_{15}$ and the updates of $x,p,c,b,e$ unchanged. Replace the last two hidden features by
\[
 u_{16}=\operatorname{ReLU}(v+2\nu-2e-2),\qquad
 u_{17}=\operatorname{ReLU}(-v+2\nu-2e-2).
\]
Their contribution to $\Delta v$ is still $u_{16}-u_{17}$. Add five hidden features
\begin{align*}
 u_{18}&=\operatorname{ReLU}(w-e),&
 u_{19}&=\operatorname{ReLU}(2w-1-2e),\\
 u_{20}&=\operatorname{ReLU}(2-2w),&
 u_{21}&=\operatorname{ReLU}(1-2w),&
 u_{22}&=\operatorname{ReLU}(\nu),
\end{align*}
and update the new registers by
\[
 \Delta w=u_{18}-u_{19},\qquad
 \Delta\nu=u_{20}-u_{21}-u_{22}.
\]
All displayed coefficients have magnitude at most two. Throughout
the $K$ scanning steps $e=\nu=1$ and $w=2^{-L}$. The accumulator
therefore follows Lemma~\ref{pw:lem:bank} with $|v|\le h/2$.
Thereafter $c=b=e=0$ and the tent gates vanish even as the
location register advances. The remaining updates reduce to
\[
 w'=\min(2w,1),\qquad \nu'=[2-2w]_0^1,\qquad v'=(1+\nu)v .
\]
Indeed $\nu$ is binary and $|v|\le1$ throughout. After $L$
doublings $(w,\nu)=(1,1)$, so one final doubling gives $(1,0)$
and $v$ stays fixed. This verifies the bound on $v$ by induction,
since $2^{L+1}h/2=\ell\le1$.

The code needs $2(K-1)$ fractional bits, $h/2$ at most $L+2$
and $w_0$ exactly $L$. The dense count is
$D_L(d+7,22)=d^2+54d+352$. A readout weight $A/(2\ell)$
gives amplitude $A$. For the positive-only version omit the
negative tent contributions as in Lemma~\ref{pw:lem:bank}.
\end{proof}
\begin{proof}[Proof of Theorem~\ref{thm:precisionlaw}]
Put $u=\min(T,b)$, $\ell_n=\log(en)$,
$\rho_L=u+\ell_n$ and $\rho_U=\ell_n$.
At radius $n^{-4}/2$, the loop log covering number is
$O_B(\min\{b+1,T+\ell_n\})$ by counting arrays and by
Lemma~\ref{pw:lem:sensitivity}. The untied log cover is
$O_B(\ell_n)$ by Lemma~\ref{pw:lem:geometry}. For internal
covers use one grid member per occupied ball of half the radius.
Zero updates and an affine readout rounded toward zero approximate
$f$ within $O_f(2^{-b})$. Lemma~\ref{pw:lem:upper} gives
$\pwE_f Q_f(\widehat f_j)\lesssim_f\rho_j/n$ for $j=L,U$.

For both classes use the dyadic partition of
Lemma~\ref{pw:lem:loggain} on $[0,1]$ or $[1/4,3/4]$.
The knots need at most $\tfrac14\log_2 n+O(1)$ fractional bits.
With one extra ReLU the increment $\psi_{a,h}(x_k)-(v)_+$
sets $v$ to the same tent value at every step from $v_0=0$.
The one-block version fits the untied budget. This supplies
gain of order $\ell_n/n$ before readout rounding.

For $u\ge\ell_n$ take the largest power of two $K\le u/2$.
Then $K>u/4$ and $K+\log_2 K+1\le2K\le\min(T,b)$ eventually.
Lemma~\ref{lem:stationarybank} implements the bank exactly.
Since $K\log(en)=o(n)$, the score calculation of
Lemma~\ref{pw:lem:largegain} gives gain $\gtrsim_f K/n$
with probability tending to one, using inward signs at a
boundary constant.

In either construction the accumulator is bounded by one.
Rounding the affine coefficients and the signed readout weight
toward zero changes predictions by $O(2^{-b})$ uniformly.
The gain changes by $O(2^{-b})(1+\pwPn|Y|)=o_{\pwProb}(\ell_n/n)$.
Thus the gains are at least $c_f\rho_j/n$ with probability tending
to one. Proposition~\ref{thm:transfermain} gives the corresponding
squared-error lower bounds. Take expectations and use~\eqref{pw:eq:metric}.
\end{proof}

At polynomial public horizons, the array uses $\Theta_B(b)$ bits.
Encoding the depth and precision costs $O(\log n+\log(b+1))=O(b)$ under the precision floor.
\subsection{Risk with rounded recurrent states}\label{app:state}
Write $Q_p(u)=2^{-p}\lfloor 2^p\pwclip_2(u)\rfloor$ coordinatewise.
The input is $Q_p(X)$, the encoder returns $Q_p(EQ_p(X)+e)$, and
each block maps $z$ to $Q_p(\Phi_\theta(z))$. The final readout uses the
stored state and the original output clip at $H$. With dyadic weights,
products and sums within an update can use integer arithmetic with denominator
$2^{2b+p}$ and a fixed number of additional range bits depending on the
widths and $M$. Only the stored coordinates persist across applications.

\paragraph{One moving tent at any horizon.}
Write $\ell_n=\log(en)$ and $v_n=\ell_n/n$. We show that both
rounded classes attain gain at least $c_f v_n$ with probability
tending to one whenever $2^{-b}=O(n^{-4})$ and
$2^{-p}\le c_0\sqrt{v_n}$ for sufficiently small $c_0>0$.

Use the interval $I$ of Lemma~\ref{pw:lem:largegain} and the
sign and partition of Lemma~\ref{pw:lem:loggain}.
Put $\bar X=Q_p(X)$ and
$s_j(X)=\psi_j(\bar X_k)$. The knots lie on both grids for
large $n$. The four-unit residual increment $s_j-(v)_+$
stores $v=s_j$ exactly after every step from $v_0=0$.
The one-block untied realization also fits the budget.

Since $2^{-p}=o(h)$, each cell and its central half have
probability $\asymp h$ under $\bar X_k$. Thus $\pwE s_j^2\asymp h^3$.
The concentration and conditional Gaussian arguments of
Lemma~\ref{pw:lem:loggain} apply to the disjoint $s_j$.
For the maximizing ray $v=\tau\gamma_j s_j$ we thus have,
with probability tending to one,
\[
 I_n(v)=\pwPn v^2\asymp_f v_n,\qquad
 f(\bar X)+v(X)\in[-H,H].
\]
Let $d_f(X)=f(\bar X)-f(X)$. As
$\|d_f\|_\infty\lesssim_f 2^{-p}$ and
$\pwPn(\varepsilon d_f)=O_{\pwProb}(2^{-p}/\sqrt n)$,
\[
 |I_n(v+d_f)-I_n(v)|
 \le 2|\pwPn(\varepsilon d_f)|
 +2\sqrt{\pwPn v^2}\,\|d_f\|_\infty+\|d_f\|_\infty^2
 \le \{C_f(c_0+c_0^2)+o_{\pwProb}(1)\}v_n .
\]
Choose $c_0$ small enough to retain half the gain.
Inward rounding of the readout changes the prediction by
$O(2^{-b})$ and the gain by $O_{\pwProb}(2^{-b})=o_{\pwProb}(v_n)$.

\begin{proof}[Proof of Theorem~\ref{thm:state}]
Put $u=\min(T,b,p)$, $\rho_L=u+\ell_n$ and $\rho_U=\ell_n$.
Write $\mathcal L,\mathcal U$ for the two rounded classes and
$\mathcal H(\mathcal G)=\log N(n^{-4}/2,\mathcal G,\|\cdot\|_\infty)$.

\paragraph{Entropy.}
We prove
\[
 \mathcal H(\mathcal L)\lesssim_B\min\{b+1,p+\ell_n,T+\ell_n\},
 \qquad \mathcal H(\mathcal U)\lesssim_B\ell_n .
\]
The coefficient grid has at most $(1+2M2^b)^{D_L}$ arrays.
For the second bound, enumerate the $(4\cdot2^p+1)^q$ stored
states. At each state test the preactivation signs and, for
each mask, compare every updated coordinate with all grid
thresholds. Include the encoder tests at every rounded input.
The resulting $J\le\exp(C_B(p+1))$ polynomial tests have degree
at most two. Lifting to monomials of degree at most two gives
a hyperplane arrangement in fixed dimension $D$ with
$O_D((1+J)^D)$ faces, including ties. Indeed, for codimension
$k$ choose $k$ independent equalities and count at most
$\sum_{i=0}^{D-k}\binom Ji$ regions on their intersection.
Each sign pattern specifies the encoder and the transition
table for every iteration. A readout mesh of step $c n^{-4}$
on the bounded state domain adds $O_B(\ell_n)$ to the log count.

Retain saturation and omit flooring. Uniform Lipschitz bounds
for the saturated updates give parameter sensitivity $C A^T$
and rounding error at most $C A^T2^{-p}$ by iteration, for
fixed $A>1$. If $p\ge C_1(T+\ell_n)$ for $C_1$ large, the
latter is at most $n^{-4}/16$, so a parameter mesh of step
$c n^{-4}A^{-T}$ gives the third bound. Otherwise the table
bound suffices. In both mesh arguments take one representative
per occupied cell and $c$ sufficiently small. For $\mathcal U$
apply the same argument to finitely many shapes with boundedly
many separate tables.

\paragraph{Risk bounds.}
Preserving the stored inputs and rounding the affine readout
inward approximates $f$ within $O_f(2^{-b}+2^{-p})=O_f(n^{-4})$.
Lemma~\ref{pw:lem:upper} gives
$\pwE_f Q_f(\widehat f_j)\lesssim_f\rho_j/n$ for $j=L,U$.
The moving tent above gives the required gain for the untied
class and for the loop when $u<\ell_n$.

For $u\ge\ell_n$ choose the largest power of two $K\le u/2$.
Then $K>u/4$ and
\[
 K+\log_2 K+1\le 2K\le\min(T,b,p).
\]
Run Lemma~\ref{lem:stationarybank} on $\bar X$.
The code needs $2(K-1)$ fractional bits and the offsets and
clock at most $\log_2K+2$. Each tent increment and each
doubling is exact on the state grid. The accumulator stays
within $[-1,1]$ and is stationary after $K+\log_2K+1$ steps.
Only the location register can saturate after scanning, when
both tent gates are already inactive.

Use the signs and amplitude in~\eqref{pw:eq:amp} for this $K$
on the original inputs. The readout multiplier is $A_n/(2|I|)$
for signed tents and $\tau A_n/(2|I|)$ at a boundary constant.
The normalized tent sum is $K/|I|$-Lipschitz,
uniformly in the signs. Input flooring and readout rounding
therefore change predictions uniformly by at most
\[
 C_f\{(K+1)2^{-p}+2^{-b}\}=O(n^{-3}).
\]
The gain changes by $O_{\pwProb}(n^{-3})$ since
$\pwPn|\varepsilon|=O_{\pwProb}(1)$. As $K\log(en)=o(n)$,
the score calculation of Lemma~\ref{pw:lem:largegain} gives
gain at least $c_f K/n$ with probability tending to one.
Proposition~\ref{thm:transfermain} with $\rho_j$ and
\eqref{pw:eq:metric} complete both lower bounds.
\end{proof}

\paragraph{A cost of coarser inputs.}
At an affine target with slope vector $\beta$, every predictor based on
$Q_p(X)$ has squared error at least $\|\beta\|_2^2 2^{-2p}/12$.
Conditional on a stored input, the coordinates are independent uniforms
on cells of length $2^{-p}$. Their conditional variance gives the claim.
This term can dominate the estimation cost at low resolution.

\begin{pwcorollary}[All state resolutions for nonconstant targets]\label{cor:coarse}
Keep the coefficient precision floor $b_n\ge4\lceil\log_2(en)\rceil+C_0$
and other hypotheses of Theorem~\ref{thm:state}, but allow any
integer $p_n\ge0$. For a fixed nonconstant affine target,
\[
 R_{L,n}^{(b_n,p_n)}(f)\asymp_f
  2^{-2p_n}+\frac{\min(T_n,b_n,p_n)+\log(en)}n,\qquad
 R_{U,n}^{(b_n,p_n)}(f)\asymp_f 2^{-2p_n}+\frac{\log(en)}n .
\]
\end{pwcorollary}
\begin{proof}
Above or at the precision floor in Theorem~\ref{thm:state},
$2^{-2p}=o(v_n)$ and the result follows from that theorem.
Below the floor $p=O(\ell_n)$, so the table bound gives
log covering numbers $O_B(\ell_n)$ for both classes.
The rounded affine comparator and Lemma~\ref{pw:lem:upper}
give the upper bound $O_f(2^{-2p}+v_n)$.
If $2^{-p}>c_0\sqrt{v_n}$, the conditional variance bound
above gives the matching lower bound since $\beta\ne0$.
Otherwise use the moving tent at the start of this subsection
and Proposition~\ref{thm:transfermain} with $\rho_n=\ell_n$.
Apply~\eqref{pw:eq:metric} in both cases.
\end{proof}

\section{Nonaffine Targets and Local Comparisons}\label{app:nonaffine}

\subsection{Untied approximation and fixed targets}\label{pw:sec:geometry}
For any nonaffine $\varphi\in C^1([0,1]^d)$ there is $a_\varphi>0$
such that for every affine $f_\star$ and scalar $\eta$,
\[
 \inf_{g\in\mathcal U_n}\|f_\star+\eta\varphi-g\|_2
 \ge a_\varphi|\eta|-e_n,\qquad
 e_n=0\ \text{in exact arithmetic},\quad e_n=C_B2^{-p}\ \text{on grids}.
\]
Remove flooring from $g$ but retain all clips. The resulting $\bar g$
satisfies $\|g-\bar g\|_\infty\le e_n$ by bounded depth and uniform
layer Lipschitz bounds. On a line each scalar ReLU or clip splits each
current interval into at most three. If $J_B$ bounds the number of these
operations, $\bar g$ has at most $P_B=3^{J_B}$ affine pieces.

Choose an interior segment on which $\varphi$ is nonaffine, since
a function affine on every segment is affine on the cube.
Its derivative along the segment is continuous and nonconstant.
Between two points with different derivatives, mark where the derivative
first reaches each of $P_B+1$ equally spaced values from the first to the second.
On each intervening interval the restriction has positive $L^2$
distance from the closed space of affine functions. By uniform
continuity these finitely many distances stay bounded below by
a common positive constant on all small parallel translates.

On each translate at least one of the $P_B$ intervals contains
no interior breakpoint of $\bar g$. On that interval the error
in $L^2$ is at least this constant times $|\eta|$. Integrate the
squared bound over a transverse disk (use the segment alone if $d=1$)
and apply the triangle inequality.

\begin{proof}[Proof of Corollary~\ref{pw:cor:dichotomy}]
At balance $u/n\asymp r_n$, $u/\log(en)\to\infty$ and $u\log(en)=o(n)$.
On grids $b,p\ge u$ meet the precision floor eventually.
At fixed affine $f$, Theorems~\ref{pw:thm:main} and~\ref{thm:state}
therefore give $R_L(f)/R_U(f)\asymp_f u/\log(en)$ in the respective models.
For nonaffine $f$, take $(f_\star,\eta,\varphi)=(0,1,f)$ above.
Since $e_n\to0$, \eqref{pw:eq:metric} yields~\eqref{pw:eq:gap}
and $R_U(f)\gtrsim_f 1$ in both models, while~\eqref{pw:eq:rn}
gives $R_L(f)\lesssim r_n$.
\end{proof}

\subsection{Proof of the near-affine comparison}\label{app:local-crossover}
\begin{proof}[Proof of Theorem~\ref{thm:local-crossover}]
By~\eqref{pw:eq:rn}, $R_L(f_n)\lesssim r_n$ uniformly over the ball at balance.

\paragraph{Stability of the gain.}
Write $Y_i=f_n(X_i)+\varepsilon_i$ and evaluate $I_n$ in
\eqref{pw:eq:contrast} with these errors. The law of $(X_i,\varepsilon_i)$ is the same for every target.
Suppose a loop candidate $a_n+v_n$
with deterministic $|a_n|\le H$ satisfies, with probability tending to one,
\[
 I_n(v_n)\ge\alpha r_n,\qquad \pwPn v_n^2\le C r_n
\]
for fixed $\alpha,C>0$. Put $h_n=f_n-a_n$. If $\|h_n\|_2^2\le c r_n$,
the variances of $\pwPn h_n^2$ and $\pwPn(\varepsilon h_n)$ are at most
$4H^2c r_n/n$ and $\sigma^2 c r_n/n$, respectively. Since $nr_n\to\infty$,
both are $o(r_n^2)$. Hence $\pwPn h_n^2\le(c+o_{\pwProb}(1))r_n$ and
$\pwPn(\varepsilon h_n)=o_{\pwProb}(r_n)$. By Cauchy--Schwarz,
\begin{align*}
 I_n(v_n-h_n)
 &= I_n(v_n)-2\pwPn(\varepsilon h_n)+2\pwPn(v_n h_n)-\pwPn h_n^2\\
 &\ge \{\alpha-2\sqrt{Cc}-c-o_{\pwProb}(1)\}r_n .
\end{align*}
Fix $c_0$ with $2\sqrt{Cc_0}+c_0<\alpha/2$. For every $c\le c_0$ the same
gain bound $\alpha r_n/2$ holds with probability tending to one.
The loop log covering number at radius $n^{-4}/2$ is $O(u)$ by
Lemma~\ref{pw:lem:sensitivity} and Appendix~\ref{app:state}.
Since $u/n\asymp r_n$, Proposition~\ref{thm:transfermain} with
$\rho_n=u$ gives $R_L(f_n)\gtrsim r_n$ by~\eqref{pw:eq:metric}.
The net argument applies to this sequence since $|f_n|\le H$ uniformly.

\paragraph{Near an affine target.}
Set $a_n=f_\star$. Use $(X_i,\varepsilon_i)$ to choose the signs in
Lemma~\ref{pw:lem:largegain} in exact arithmetic. On grids use the stationary construction
in Appendix~\ref{app:state} with $K\asymp u$.
Both give gain $\gtrsim u/n$ with probability tending to one,
including the inward signs at a boundary constant. At most one tent
is nonzero at each point and its scaled height is $O(\sqrt{u/n})$.
The grid error is $O(n^{-3})$. Thus $\pwPn v_n^2\lesssim u/n$,
as required.

The untied class contains $f_\star$ in exact arithmetic and a
uniform $O(2^{-b}+2^{-p})$ approximant on grids by rounding its
affine readout. Lemma~\ref{pw:lem:geometry} and Appendix~\ref{app:state}
give log covering number $O(\log(en))$ at the same radius.
Lemma~\ref{pw:lem:upper} and~\eqref{pw:eq:metric} therefore give
$R_U(f_n)\lesssim\delta_n^2+\log(en)/n$. Dividing by the loop
lower bound gives the first assertion with a constant independent of
$c\le c_0$. Decreasing $c$ and using $\log(en)/n=o(r_n)$ gives $R_U<R_L$ eventually.

\paragraph{Along a fixed direction.}
On grids $p\ge u\ge c_- u_\star$, so $e_n=o(\sqrt{r_n})$ in both models.
For $\eta_n^2\ge r_n$ and all large $n$, Appendix~\ref{pw:sec:geometry} gives
\[
 \inf_{g\in\mathcal U_n}\|f_n-g\|_2\ge \tfrac12 a_\varphi|\eta_n|.
\]
By~\eqref{pw:eq:metric}, every untied estimator thus incurs risk
$\gtrsim_\varphi\eta_n^2$. Dividing proves the second assertion.
\end{proof}

\needspace{16\baselineskip}

\paragraph{Dependence on the direction.}
\begin{pwproposition}[A moving direction]\label{prop:hinge}
Under Theorem~\ref{thm:local-crossover} in exact arithmetic with
$d=1$, $s=H=2$, $q\ge7$ and $r\ge18$, there exist $C^{1,1}$ targets
$f_n$ in the ball with $\operatorname{dist}_2^2(f_n,\pwAff)/r_n\to\infty$,
yet $R_U(f_n)=o(r_n)$ and $R_L(f_n)\asymp r_n$.
\end{pwproposition}
\begin{proof}
Let $a=r_n^{1/3}$, $t=x-1/2$ and $g_n=a(t)_+$. For $a<1/2$
replace $g_n$ on $|t|\le a$ by $(t+a)^2/4$ to obtain $f_n$.
Use zero for earlier indices. Values and slopes match at $\pm a$
and $f_n'$ is $1/2$-Lipschitz, so $f_n$ lies in the ball. Eventually
\[
 \|f_n-g_n\|_2^2=2\int_0^a (a-t)^4/16\,dt=a^5/40=o(r_n),
 \qquad \operatorname{dist}_2(g_n,\pwAff)
 =a\operatorname{dist}_2((t)_+,\pwAff)\asymp a .
\]
Since $r_n=o(a^2)$, the triangle inequality gives the separation.
One untied ReLU realizes $g_n$, so Lemma~\ref{pw:lem:upper}
gives $R_U(f_n)\lesssim a^5+\log(en)/n$.

Add one state and one hidden unit to the zero-target bank of
Lemma~\ref{pw:lem:largegain} to accumulate $(t)_+$ each step.
Read it with weight $a/T_n$. This realizes $g_n+v_n$ without
clipping eventually, since both terms vanish uniformly.
Gain stability with $a_n=g_n$ gives $R_L(f_n)\gtrsim r_n$.
Apply~\eqref{pw:eq:rn} for the upper bound.
\end{proof}

\begingroup
\subsection{Risk after validation with an affine alternative}\label{app:validation}
To study how validation changes the risk ordering,
we give both networks the same affine alternative.
On $m=\lfloor n/2\rfloor$ observations, compute both full fits
with tolerance $\kappa/m$ and the constrained affine fit of
Section~\ref{sec:gain-rule}, rounding its readout on grids. For each network, replace the
affine fit by the full fit only if this reduces squared
loss on the remaining data. Write $\widetilde R_L$ and $\widetilde R_U$
for the resulting risks.

\begin{pwtheorem}[Risk reversal after validation]\label{thm:validation}
Under Theorem~\ref{thm:local-crossover}, let $M>H$,
$B\ge D_U(d+1,1,1)$ and $v_n=\log(en)/n$.
For any $f_n$ in the ball with $\|f_n-f_\star\|_2^2=o(v_n)$,
$\widetilde R_L/\widetilde R_U\to1$. At $f_\star$ both risks have order $1/n$.

For $f_n=f_\star+\eta_n\varphi$ in the ball with a fixed
smooth nonaffine direction $\varphi$ of unit $L^2$ norm as
in Theorem~\ref{thm:local-crossover},
\[
\begin{aligned}
 \liminf_n\widetilde R_L/\widetilde R_U&>1
 &&\text{if } v_n\ll\eta_n^2\ll r_n,\\
 \widetilde R_L/\widetilde R_U&\to0
 &&\text{if } r_n\ll\eta_n^2,
\end{aligned}
\]
where $a_n\ll b_n$ means $a_n/b_n\to0$.
\end{pwtheorem}

At affine targets, the cost of fitting noise is of order
$v_n$ for untied networks and $r_n$ for loops. Below both scales,
both procedures select the common affine fit with
probability tending to one.

Between the scales, validation still favors the affine
fit over the loop. A single ReLU can explain a fixed
fraction of the residual after affine projection.
This gain outweighs the untied noise cost, giving
the untied fit a strict advantage even though both
risks are of order $\eta_n^2$. When $r_n\ll\eta_n^2$, the
loop risk is $O(r_n)$ while untied approximation
error alone is bounded below by a multiple of $\eta_n^2$.

\begin{proof}[Proof of Theorem~\ref{thm:validation}]
We prove the result for squared Hellinger risk and for mean squared prediction error.
Independence allows us to condition on the training observations when comparing
the two predictions on the validation sample.
The proof works whenever $m/n$ tends to a constant in $(0,1)$.
In particular, resolution balanced for $n$ remains balanced for $m$.
For brevity, write $Q=Q_{f_n}$ and $k=n-m$.

\paragraph{One common affine estimate.}
Put $Z=(1,X^\top)^\top$. Let $K=\Theta_{\rm aff}$ be the compact convex coefficient
set in Appendix~\ref{app:candidate-fitting}. Define $\theta_n$ and $\widehat\theta$ by
minimizing population and training squared error over $K$, respectively, choosing
the minimum norm in case of ties. Write
\[
 \beta_n^2=Q(Z^\top\theta_n),\qquad
 a^\circ(x)=(1,x^\top)\widehat\theta,\qquad
 s_n=\beta_n^2+n^{-1}.
\]
With exact arithmetic use $a=a^\circ$. On grids store the input coordinates,
use zero residual updates, round the readout coefficients toward zero and
clip the output at $H$. Both classes contain this same $a$. Repeated storage
of the unchanged state incurs no further error. Since $b,p\ge u\asymp u_\star$,
$\|a-a^\circ\|_\infty=O(2^{-b}+2^{-p})=o(n^{-j})$ for every fixed $j>0$.

Write $A=Q(a)$, $G_m=\mathbb P_m ZZ^\top$ and
$S_m=\mathbb P_m Z(Y-Z^\top\theta_n)$, where $\mathbb P_m$ averages the training observations.
We first establish
\begin{equation}\label{eq:pilot-moments}
 \mathbb E A\asymp s_n,\qquad \mathbb E A^2\lesssim s_n^2,\qquad
 \mathbb E\|\widehat\theta-\theta_n\|^4\lesssim n^{-2}
\end{equation}
when $\|f_n-f_\star\|_2\to0$.
With $\Delta=\widehat\theta-\theta_n$, population optimality gives
$\Delta^\top\mathbb E S_m\le0$ and training optimality gives
$\Delta^\top G_m\Delta\le 2\Delta^\top S_m$.
Off an exponentially unlikely event, the smallest eigenvalue of $G_m$
is bounded below as in Appendix~\ref{app:candidate-fitting}. Thus
$\|\Delta\|\lesssim\|S_m-\mathbb E S_m\|$ there.
The centered score is an average of independent vectors with bounded
fourth moments in fixed dimension. Its fourth moment is $O(m^{-2})$
by expanding each coordinate's fourth power. Compactness handles the
exceptional event. This proves the third bound and both upper bounds for $A$.

For the lower bound, $Q(a^\circ)\ge \beta_n^2$ suffices if $n \beta_n^2\ge1$.
Otherwise choose a fixed $\theta'\in K$ different from the coefficients of $f_\star$.
Since $\beta_n\le\delta_n\to0$ and $\mathbb E ZZ^\top$ is positive definite,
$w_n=\theta'-\theta_n$ stays bounded away from zero in norm.
The first-order condition $(w_n-\Delta)^\top(S_m-G_m\Delta)\le0$ gives
\[
 w_n^\top S_m\le(\|S_m\|+\|G_m\|\|w_n\|)\|\Delta\|.
\]
Conditional on the inputs, $\sqrt m\,w_n^\top S_m$ is Gaussian with variance
$\sigma^2w_n^\top G_m w_n$, bounded below with probability tending to one.
The expected absolute value of its conditional mean is at most
$C\sqrt m\,\beta_n\le C$ by Cauchy--Schwarz. Also $\|S_m\|=o_{\mathbb P}(1)$.
Thus with probability bounded away from zero, $w_n^\top S_m\ge c/\sqrt m$
and $\|S_m\|\le1$. On this event $\|\Delta\|\gtrsim m^{-1/2}$.
Population optimality gives
$Q(a^\circ)\ge \beta_n^2+\Delta^\top(\mathbb E ZZ^\top)\Delta$.
Rounding changes the expectation by $o(n^{-1})$. This proves
\eqref{eq:pilot-moments}, including at the boundary of the affine constraints.

\paragraph{Selecting between a full fit and the affine estimate.}
Let $D=Q(\widehat g)$ for one of the full fits and let $E$ be the event that
validation selects it. Conditional on training, the two candidates are fixed.
Applying \eqref{pw:eq:twosidedcontrast} to the $k$ validation observations
shows that on $D\ge10A$,
\[
 \Pr(E\mid\text{training})\le 8\exp(-c kD).
\]
Indeed the difference between validation losses is at least
$3D/8-15A/8-16(H^2+\sigma^2)t/k$ except with probability $8e^{-t}$.
Use $t=kD/\{100(H^2+\sigma^2)\}$, with the trivial probability bound for small $t$.

Suppose $D/s_n\to\infty$ in probability. By~\eqref{eq:pilot-moments}, $A/s_n=O_{\mathbb P}(1)$,
so $F=\{D<10A\}$ has probability tending to zero. Hence
\[
 \frac{\mathbb E[(A+D)\mathbf 1_E]}{s_n}
 \le \frac{11(\mathbb E A^2)^{1/2}}{s_n}\Pr(F)^{1/2}
 +\frac{9}{k s_n}\mathbb E[kD e^{-ckD}]=o(1).
\]
Indeed $ks_n$ is bounded below and $kD\to\infty$ in probability, so the bounded
integrand converges to zero in probability. Likewise $\Pr(E)\le\Pr(F)+8\mathbb E e^{-ckD}=o(1)$. Thus
\begin{equation}\label{eq:validation-transfer}
 \Pr(E)\to0,\qquad \mathbb E[(A+D)\mathbf1_E]=o(s_n).
\end{equation}
By~\eqref{pw:eq:metric}, replacing the affine estimate by the selected fit changes
either expected loss by $o(s_n)$.

\paragraph{Signals near an affine function.}
The proof in Appendix~\ref{app:local-crossover} gives $Q_L\gtrsim r_n$
with probability tending to one for $\delta_n^2=o(r_n)$, where here
$Q_L=Q(\widehat g_L)$ and $Q_U=Q(\widehat g_U)$.
For $\delta_n^2=o(v_n)$, the analogous bound is $Q_U\gtrsim v_n$.
To see this, at $f_\star$ take the maximizing tent in Lemma~\ref{pw:lem:loggain}
or its rounded version in Appendix~\ref{app:state}.
Its gain is at least a constant times $v_n$, and its empirical squared
norm about $f_\star$ is $O_{\mathbb P}(v_n)$ by the same Gaussian maximum
bound, with negligible rounding error. In the gain expansion of
Appendix~\ref{app:local-crossover}, take $h_n=f_n-f_\star$.
Then $\mathbb P_m h_n^2=o_{\mathbb P}(v_n)$ by Markov's inequality and
$\mathbb P_m(\varepsilon h_n)=o_{\mathbb P}(v_n)$ by its variance bound.
The mixed term is $o_{\mathbb P}(v_n)$ by Cauchy--Schwarz. The untied log
cover is $O(\log(em))$, so Proposition~\ref{thm:transfermain} gives the asserted
prediction bound for every full untied fit.
Since $s_n\le\delta_n^2+1/n=o(v_n)$, \eqref{eq:validation-transfer} applies
to both fits. Their selected risks therefore agree to first order by
\eqref{eq:pilot-moments} and \eqref{pw:eq:metric}. At $f_\star$ we have $s_n=1/n$.

\paragraph{Why an intermediate departure favors the untied fit.}
Now $v_n\ll\eta_n^2\ll r_n$. Let $\Pi$ denote orthogonal projection onto the
unrestricted affine space in $L^2$, $h=\varphi-\Pi\varphi$ and $J=\|h\|_2^2>0$.
The affine estimate has squared error at least $\eta_n^2J$ before rounding.
Also $s_n\asymp\eta_n^2$, and \eqref{eq:validation-transfer} applies to the loop.
The fourth moment of $\|a-f_n\|_\infty$ is $O(\eta_n^4+n^{-2})$ by
\eqref{eq:pilot-moments}, equivalence of norms on affine functions and
$\|Z^\top\theta_n-f_\star\|_2\le 2|\eta_n|$. Taylor expansion in
\eqref{pw:eq:hell} thus yields
\begin{equation}\label{eq:pilot-leading}
 4\sigma^2\widetilde R_L(f_n)\ge \eta_n^2 J+o(\eta_n^2).
\end{equation}

There exists a single ReLU $\rho(x)=(v^\top x-z)_+$ correlated with $h$.
Otherwise $h$ would be orthogonal to every continuous piecewise linear
function of $v^\top x$, since it is already orthogonal to affine functions.
Uniform approximation on each compact projection interval would then give
$\langle h,(v^\top x)^j\rangle=0$ for every $v$ and integer $j\ge0$.
Comparing coefficients as a polynomial in $v$ would give orthogonality to
all polynomials, impossible by polynomial density.
Rescale the ridge so that its parameters and values have absolute value at most one.
Put $\alpha=\langle h,\rho\rangle/\|\rho\|_2^2$ and
$\Delta_\rho=\langle h,\rho\rangle^2/\|\rho\|_2^2>0$.
An untied block stores $x$ and one extra coordinate initialized at zero.
It writes $\rho(x)$ in that coordinate. Read out
$f_\star+\eta_n(\Pi\varphi+\alpha\rho)$ and clip at $H$.
This uses $d+1$ state coordinates and one hidden unit.
Each slope and the intercept of $f_\star$ are bounded by $H$ under $s>1$.
Since $M>H$ and $\eta_n\to0$, all coefficients meet the bound eventually. Rounding contributes $o(|\eta_n|)$ in uniform norm,
and clipping cannot increase squared error. Hence
\[
 \inf_{g\in\mathcal U_n}Q(g)\le\eta_n^2(J-\Delta_\rho)+o(\eta_n^2).
\]

To preserve the strict improvement, sharpen the leading factor in the oracle bounds.
For each fixed $\epsilon>0$, Lemmas~\ref{pw:lem:upper} and~\ref{lem:finitebits}
hold with $5$ replaced by $1+\epsilon$ and enlarged additive constants.
Indeed, for any small fixed $\xi>0$, the same two tail bounds give
$|Q_m-Q|\le\xi Q+C_\xi t/m$ and $|V_m|\le\xi Q_m+C_\xi t/m$ by Young's
inequality, with $C_\xi=O((H^2+\sigma^2)/\xi)$. The factors on $Q$ in \eqref{pw:eq:twosidedcontrast}
become $(1-\xi)^2$ and $(1+\xi)^2$. Choose $\xi$ with
$((1+\xi)/(1-\xi))^2\le1+\epsilon$. The net remainder and tail integration retain their orders.
Apply this bound to the full untied fit and conditionally to the two validation
candidates. The combined remainder is $O_\epsilon(v_n)=o(\eta_n^2)$, giving
\[
 4\sigma^2\widetilde R_U(f_n)
 \le (1+\epsilon)^2\eta_n^2(J-\Delta_\rho)+o_\epsilon(\eta_n^2).
\]
Take $\epsilon$ small enough that $(1+\epsilon)^2(J-\Delta_\rho)<J$.
Comparison with \eqref{eq:pilot-leading} proves the strict inequality.
For the matching lower order, Appendix~\ref{pw:sec:geometry} gives a uniform distance
at least $a_\varphi|\eta_n|-e_n$ for the entire untied class. Since $e_n=o(|\eta_n|)$,
both selected risks are of order $\eta_n^2$ by~\eqref{eq:pilot-moments},
\eqref{eq:validation-transfer} and~\eqref{pw:eq:metric}. For mean squared prediction
error the same comparison omits the Hellinger expansion.

\paragraph{Stronger departures.}
Apply Lemma~\ref{lem:finitebits} conditionally and then use
Theorem~\ref{thm:smooth-risk}. This gives selected loop risk $O(r_n)$.
Each possible output of the untied procedure belongs to $\mathcal U_n$.
Appendix~\ref{pw:sec:geometry} bounds its risk below by a positive constant times
$\eta_n^2$ when $r_n=o(\eta_n^2)$. This proves the last assertion.
\end{proof}

\paragraph{An affine alternative for the loop alone.}
At balance $\widetilde R_L(f)/R_U(f)\to0$ at every fixed target in the ball.
At affine targets the numerator has order $1/n$ and full untied risk has order
$\log(en)/n$. Elsewhere the former vanishes while the latter stays bounded
away from zero. Theorem~\ref{thm:validation} isolates the effect of offering the
same alternative to both networks.
\endgroup

\begingroup
\subsection{A common approximation and different fitted risks}\label{app:ridge-example}
For the interaction used in Section~\ref{sec:sweep}, the constant-factor comparison
in Theorem~\ref{thm:validation} can be made explicit. In four dimensions put
$z_i=x_i-1/2$, $\mathcal I=\{(1,2),(3,4)\}$ and
\[
 \varphi(x)=6\sqrt 2\sum_{(i,j)\in\mathcal I}z_i z_j,\qquad
 W(x)=\sum_{(i,j)\in\mathcal I} \bigl(|z_i+z_j|-|z_i-z_j|\bigr).
\]
Each product is orthogonal to every affine function and has second moment
$1/144$. The products are independent, so $\Pi\varphi=0$ and $\|\varphi\|_2=1$.
Take $B\ge D_U(5,8,1)=124$ under the width assumptions of
Theorem~\ref{thm:validation}. If $f_\star+\eta_n\varphi$ stays in the ball and $v_n\ll\eta_n^2\ll r_n$, then
\begin{equation}\label{eq:interaction-ratio}
 \limsup_{n\to\infty}
 \frac{\widetilde R_U(f_\star+\eta_n\varphi)}
      {\widetilde R_L(f_\star+\eta_n\varphi)}
 \le \frac{1}{25}.
\end{equation}
The same bound holds for mean squared prediction error. Appendix~\ref{app:window} studies this interaction under different selection rules.

\paragraph{Projection onto a one-block approximation.}
For one pair put $U=2|z_i|$, $V=2|z_j|$ and $S=\operatorname{sign}(z_i z_j)$.
Then $U,V$ are independent uniforms on $[0,1]$ and $S$ is an independent fair sign.
The corresponding term in $W$ is $S\min(U,V)$, and $z_i z_j=SUV/4$.
By symmetry,
\[
 \mathbb E\min(U,V)^2=2\int_0^1\!\!\int_0^v u^2\,du\,dv=\frac16,\qquad
 \frac14\mathbb E[UV\min(U,V)]=\frac12\int_0^1\!\!v\int_0^v u^2\,du\,dv=\frac1{30}.
\]
Consequently $\|W\|_2^2=1/3$ and $\langle\varphi,W\rangle=2\sqrt2/5$.
Projection onto $W$ leaves
\[
 \left\|\varphi-\frac{6\sqrt2}{5}W\right\|_2^2
 =1-\frac{\langle\varphi,W\rangle^2}{\|W\|_2^2}
 =\frac1{25}.
\]

\paragraph{Realization in both classes.}
Store the four inputs and a fifth coordinate initialized to zero.
For each pair, four ReLUs compute the positive and negative parts of
$x_i+x_j-1$ and $x_i-x_j$. One residual block writes $W$ into the fifth
coordinate, using $D_U(5,8,1)=124$ coefficients including the encoder
and readout. A loop can implement the same function at any depth.
For the current fifth coordinate $w$, two more hidden units add
$-(w)_++(-w)_+=-w$ to the increment, so each step replaces $w$ by $W$.
Both designs embed by zero padding in the respective classes, even with the
loop widths $(11,24)$ used in Appendix~\ref{app:window}.
On rounded inputs $W$ lies on the state grid in $[-2,2]$ and is stored exactly.

Read out $f_\star+\eta_n(6\sqrt 2/5)W$ and clip at $H$. Rounding the input
and readout costs $O(2^{-p}+2^{-b})=o(|\eta_n|)$ in uniform norm.
Thus either class contains a predictor of squared error at most
$\eta_n^2/25+o(\eta_n^2)$. For fixed $\epsilon>0$, the two oracle comparisons in
Appendix~\ref{app:validation} bound $4\sigma^2\widetilde R_U$ by
$(1+\epsilon)^2\eta_n^2/25+o_\epsilon(\eta_n^2)$.
Divide by~\eqref{eq:pilot-leading} with $J=1$, take the limit superior, then let
$\epsilon\downarrow0$ to obtain~\eqref{eq:interaction-ratio}.
\endgroup

\section{Selecting the loop depth}\label{app:adaptive}
We prove Theorem~\ref{thm:selection} for any independent split with training and
validation sizes $m,k\asymp n$. The depth grid $\mathcal T$ consists of the
powers of two up to $T$ and $T$ itself. Write $\ell=\log(en)$, $u_t=\min(t,b,p)$
and $u=u_T$, with exact resources
counted as infinite. The following bounds hold for $T\le n^C$,
$\ell\le u$, $u\ell=o(n)$ and each finite precision at least
$8\lceil\log_2(en)\rceil$. These conditions hold eventually at the balance
in Theorem~\ref{thm:selection}. We use sufficiently large fixed $q,r,M$ with
$M>\max(2,H)$ and fixed $B\ge D_L(q,r)$ throughout.

\subsection{An oracle bound local to the affine target}
Suppose $f=f_\star+\rho h$ belongs to the ball, where $f_\star$ is affine in the ball,
$0\le\rho\le1$ and $h\in\mathcal H_d^s(1)$. We claim that at each depth
\begin{equation}\label{eq:local-depth-approx}
 \inf_{g\in\mathcal L_t}Q_f(g)\lesssim \rho^2 u_t^{-a}+n^{-8},
 \qquad a=2s/d ,
\end{equation}
where $\mathcal L_t$ denotes the full loop class at depth $t$.
Indeed, the projection argument in Appendix~\ref{app:dependencies} and
Lemma~\ref{lem:multicode} with clipping level one give a predictor $h_t$
at depth $t-1$ with $Q_h(h_t)\lesssim u_t^{-a}$. Use zero for bounded $u_t$.
Copy the input coordinates into unchanged registers. In one additional
register, overwrite the old value $v$ by $-1+(z+1)_+-(z-1)_+$ at each step,
where $z$ is the preceding raw polynomial readout. The residual increment
cancels $v$ using $(-v)_+-(v)_+$. The construction uses a fixed dyadic readout,
so the last step supplies the clipped $h_t$ up to state rounding, including on
inputs where digit extraction fails. Use the copies to read out $f_\star$,
add $\rho h_t$ and clip at $H$. Rounding the affine coefficients, input and
multiplier costs $O(2^{-b}+2^{-p})$ uniformly, proving~\eqref{eq:local-depth-approx}.
Only this comparison function uses the decomposition of $f$.

At radius $m^{-4}/2$ the log covering number of $\mathcal L_t$ in the
uniform norm is $O(u_t+\ell)$ by Appendices~\ref{pw:sec:upper} and~\ref{app:state}.
Apply Lemma~\ref{pw:lem:upper} to each training fit. Conditional on training,
Lemma~\ref{lem:finitebits} bounds the validation risk by a constant times the
smallest conditional error plus $O(\log(e|\mathcal T|)/k)$. Taking expectations
and using $\mathbb E\min_t Q_f(\widehat g_t)\le\min_t\mathbb E Q_f(\widehat g_t)$ yields
\begin{equation}\label{eq:depth-oracle}
 R_{\rm AL}\lesssim v_n+\min_{t\in\mathcal T}
 \{\rho^2u_t^{-a}+u_t/n\}
 \lesssim v_n+\rho^2u^{-a}+\rho^2(1+n\rho^2)^{-a/(1+a)} .
\end{equation}
For the second inequality, the grid contains a depth between half of
$\min\{u,(1+n\rho^2)^{1/(1+a)}\}$ and that value.
Along the direction of Theorem~\ref{thm:selection},
take $\rho=|\eta_n|\|\varphi\|_{C^s}$ and absorb the sign into $h$.
At balance $u_t=t$ for $t\le T$, so the first inequality gives~\eqref{eq:select-bound}.
In the range of~\eqref{eq:adaptive-order}, $1\ll(n\eta_n^2)^{1/(1+a)}\ll T$.
A grid depth of this order gives
$R_{\rm AL}\lesssim_\varphi v_n+\eta_n^2(n\eta_n^2)^{-a/(1+a)}=o(\eta_n^2)$.

\subsection{Risk comparison for adaptive and prespecified depths}\label{app:positive-depths}
\begin{proof}[Proof of Theorem~\ref{thm:selection}]
\textbf{Global risk.}
Let $R_{L,t}$ be the risk of a full loop fit at depth $t$ on the $m$ training
observations. Conditional on training, compare the validation choice with $T$
in Lemma~\ref{lem:finitebits}. Taking expectations and using~\eqref{pw:eq:metric} gives
\[
 R_{\rm AL}(f)\lesssim R_{L,T}(f)+\frac{\log(e|\mathcal T|)}{k}.
\]
The first term is uniformly $O(r_n)$ by~\eqref{pw:eq:rn} since $T\asymp m^{d/(2s+d)}$.
The second is $O(v_n)=o(r_n)$. The minimax lower bound
\citep{stone1982,schmidt2020} gives the matching order.

\textbf{Local risk and training selection.}
Write $w=T/m\asymp r_n$. We first record the noise bound at any
deterministic depth $t\le T$ with $n\eta_n^2=o(t)$. Then
$\ell\ll t$, $t\ell=o(m)$ and $u_t=t$. By Lemma~\ref{lem:stationarybank} and
Appendix~\ref{app:state}, the depth-$t$ sign bank yields gain $\gtrsim t/m$
at $f_\star$ with empirical squared perturbation $O(t/m)$ with probability
tending to one. The stability argument in Appendix~\ref{app:local-crossover}
applies with $t/m$ in place of $r_m$, since
$\|f_n-f_\star\|_2^2=\eta_n^2=o(t/m)$ and $t\to\infty$.
The log cover is $O(t+\ell)=O(t)$. Proposition~\ref{thm:transfermain} therefore gives
$R_{L,t}(f_n)\gtrsim t/m$. Comparison with the rounded affine readout in
Lemma~\ref{pw:lem:upper} gives the matching upper bound.

At $T$ this yields $R_L\asymp w$. For the additional comparison in Section~\ref{sec:sweep},
write $R_{\rm tr}$ for the risk of selecting among the same loop fits
by training loss. The training-selected fit satisfies
\eqref{pw:eq:mle} over the union of depth classes, since each fit is within
$\kappa/m$ of its own infimum. The same witness at $T$ and the union log cover
$O(T+\ell+\log|\mathcal T|)=O(T)$ give $R_{\rm tr}\asymp w$ by the same argument.

For the untied fit, comparison with the affine readout gives
$R_U\lesssim v_n+\eta_n^2$. The distance bound in Appendix~\ref{pw:sec:geometry} gives
$R_U\gtrsim_\varphi\eta_n^2$ since the rounding term is $o(|\eta_n|)$.
Equation~\eqref{eq:depth-oracle} gives $R_{\rm AL}=o(\eta_n^2)$, proving~\eqref{eq:adaptive-order}.

\textbf{Prespecified depths.}
For any deterministic $1\le t=t_n\le T$, \eqref{pw:eq:rn} bounds worst-case
risk below by a multiple of $t^{-a}$, where $a=2s/d$.
A worst-case bound $O(r_n)$ forces $t\gtrsim r_n^{-1/a}=u_\star$,
hence $t\asymp T$. The noise bound above gives $R_{L,t}(f_n)\asymp r_n$.

If $R_{L,t}(f_n)=O(\eta_n^2)$, then $t=O(n\eta_n^2)$. Otherwise along a
subsequence $t/(n\eta_n^2)\to\infty$, and the same noise bound gives
$R_{L,t}(f_n)\gtrsim t/m\gg\eta_n^2$, a contradiction. Consequently
\[
 \sup_{f\in\mathcal H_d^s(H)} R_{L,t}(f)
 \gtrsim (n\eta_n^2)^{-a}=r_n(r_n/\eta_n^2)^a\gg r_n .
\]
For a given signal sequence, take $t=\lceil n\eta_n^2\rceil$.
Since $\ell\ll n\eta_n^2\ll T$, \eqref{pw:eq:rn} gives this worst-case order.
By~\eqref{eq:local-depth-approx} and Lemma~\ref{pw:lem:upper},
$R_{L,t}(f_n)\lesssim_\varphi v_n+\eta_n^2t^{-a}+t/n=O(\eta_n^2)$.
\end{proof}

\paragraph{The affine endpoint.}
For $\rho=0$, \eqref{eq:depth-oracle} gives $R_{\rm AL}\lesssim v_n$.
We show that with probability tending to one all positive-depth training fits
have error at least $c v_n$. For $u_t\le 8\ell$ a single moving tent
works simultaneously at every depth by Appendix~\ref{app:state}. Its gain
is at least $c'v_n$ by Lemma~\ref{pw:lem:loggain}. The union log cover is
$O(\ell)$, so the uniform gain bound in the proof of
Proposition~\ref{thm:transfermain} applies to every fit attaining half this gain.

Group remaining depths by the largest power of two $K\le u_t/2$.
Within a group the stationary bank is common, and the union log cover is $O(K)$.
The cell mass bounds in Lemma~\ref{pw:lem:largegain} fail with total probability
at most $Cu\exp(-cm/u)=o(1)$. Given good masses, the independent standardized
Gaussian cell scores exceed a fixed positive threshold in the allowed direction
on a positive fraction of cells except with probability $Ce^{-cK}$.
With the small amplitude of Appendix~\ref{app:state} this gives gain $\gtrsim K/m$.
The exponential bound of Proposition~\ref{thm:transfermain} costs another
$Ce^{-cK}$ per group on the common loss discretization event.
Summing over dyadic $K$ proves the claim. Hence $R_{\rm AL}\asymp v_n$,
as for the untied fit.

\subsection{Selecting depth and retaining an affine alternative}\label{app:combined}
At an affine target, even the shallowest full loop fit can profit in training
from a moving tent. To remove this cost, give the selected loop one final
comparison. Under the resource conditions of Theorem~\ref{thm:selection}, split the
data into three independent parts of sizes proportional to $n$. On the first,
fit the loops from Section~\ref{sec:adaptive} and the constrained affine candidate
of Appendix~\ref{app:validation}, with the same rounding convention. On the second,
choose a loop depth by validation. On the third, return whichever of the
selected loop and the affine fit has smaller squared loss, choosing the
affine fit in a tie.

Write $\widehat g_{\rm val},\widehat g_{\rm aff}$ for the two candidates,
$\widehat g_{\rm final}$ for the result and $k_3$ for the last sample size.
Conditional on the first two samples, Lemma~\ref{lem:finitebits} applies to
two fixed predictors. Taking expectations gives
\[
 \mathbb E Q_f(\widehat g_{\rm final})
 \le 5\min_{j\in\{\mathrm{aff},\mathrm{val}\}}
            \mathbb E Q_f(\widehat g_j)
   +\frac{48(H^2+\sigma^2)\{\log 8+1\}}{k_3}.
\]
By~\eqref{pw:eq:metric}, the final Hellinger risk is at most a constant times the
smaller candidate risk plus $O(n^{-1})$. It is therefore $O(n^{-1})$ at
each affine truth by~\eqref{eq:pilot-moments} and $o(\eta_n^2)$ in the
intermediate range by Theorem~\ref{thm:selection}. To see that the worst-case
risk is $O(r_n)$, apply Lemma~\ref{lem:finitebits} on the second sample
and compare with depth $T$. Equation~\eqref{pw:eq:rn} gives that candidate
risk $O(r_n)$ uniformly over the ball. The selection cost
$O(\log(e|\mathcal T|)/n)$ is $o(r_n)$. Each split retains a fixed fraction
of the data, so the balanced depth has the same order throughout.

At an affine truth, the simultaneous lower bound in
Appendix~\ref{app:positive-depths} gives $nQ_f(\widehat g_{\rm val})\to\infty$
in probability. Conditional on the first two samples, the affine fit and
the selected loop are fixed. Apply~\eqref{eq:validation-transfer} with
$s_n=1/n$ to the independent third sample. Replacing the affine fit by
the final choice changes its expected risk by $o(n^{-1})$.
Equations~\eqref{eq:pilot-moments} and~\eqref{pw:eq:metric} therefore give
final risk of order $1/n$.

\section{Numerical protocols}\label{app:experiments}
\subsection{Multiscale prediction}\label{app:momentstudy}
For the interactions of Section~\ref{sec:moments}, take $s=2$ and $H=4$.
Each of 32 independent draws pairs grid resolutions and training sizes
and uses 8192 fresh noiseless test inputs. We estimate the moments from
all training observations, bound level-$j$ differences by $64\cdot4^{-j}$
in absolute value and truncate them to $3J-j$ fractional bits. Each signed
numerator occupies $w_j=8+3(J-j)$ bits. We retain $3J+2$ input bits
and clip the decoded fit at four.

At $d=4$ and $n=65536$, mean test MSE falls from $0.046$ on 16 cells to
$0.007$ on 256 cells and rises to $0.071$ on 4096 cells (Figure~\ref{fig:resolution}).
On 16 cells the raw MSE is $0.014$. Using the same draws and test inputs,
bounding coefficients leaves this value unchanged to four decimals,
rounding them adds $0.030$ and rounding inputs adds $0.002$.

Write $h=2^{-J}$, $m=h^{-d}$, and let $t_i$ be the centered within-cell
coordinate of $X_i$ in units of the side length, here indexing features.
For the orthonormal system of local constants and linear terms, the sum
of squared basis functions at $X$ is $V(X)=m(1+12\sum_i t_i^2)$.
Let $\widetilde f$ denote the raw moment fit with no clipping or rounding.
Orthonormality and unbiased sample moments give
\[
 \pwE Q_f(\widetilde f)
 = B_J +\frac{\pwE[(f(X)^2+\sigma^2)V(X)]-\|P_J f\|_2^2}{n},
 \qquad B_J=\frac{d h^4}{18}.
\]
The cross products between distinct pairs vanish by symmetry.
Writing $X_i$ as its cell center plus $ht_i$, the center is
independent of $t_i$ and $\pwE t_i^3=0$. Thus
$\operatorname{Cov}((X_i-1/2)^2,t_i^2)=h^2(1/80-1/144)=h^2/180$.
Since
$\pwE(X_i-1/2)^2=1/12$, it follows that
\[
 \pwE[(f(X)^2+\sigma^2)V(X)]
 = m\{(d+1)(d/18+\sigma^2)+4dh^2/45\},\qquad
 \|P_J f\|_2^2=d/18-B_J.
\]

\paragraph{Network evaluation of fitted polynomials.}\label{app:compiled}
We specialize Lemma~\ref{lem:multicode} to local linear records.
Both networks use the same instructions. Each symbol $a$
is the base-128 digit $2a+1$. At stack value $z$ let
$H_i=[128z-2i]_0^1$ for each symbol index and take the
test beyond the last index to be zero. The block sets the next
flags to $H_i-H_{i+1}$, replaces $z$ by $128z-H_0-2\sum_{i>0}H_i$,
and executes the old flags. Gating a row subtracts
$16(1-\mathrm{flag})$ from its preactivation, enough to
suppress each inactive row on the register cube.

For the numerical design each input is a multiple of $2^{-53}$ in $[0,1)$.
To obtain a digit of a remainder $v$, start at $(2v-1+2^{-53})_+$
and apply $w\mapsto\min(2w,1)$ 53 times. This returns one at a tie
and zero at the grid point immediately below. Keep the first $3J+2$
digits as in the direct calculation. On level $j$, append the address
bits in order of significance, cycling through coordinates. Permute
the records once into the same order. The resulting integer index
is stored times $h=2^{-jd}$. Each scanned record subtracts $h$
from this register. At its old value $r$, the three-ReLU tent
$(h-|r|)_+$ therefore selects precisely the required record.
The scale $h$ is generated by halving once per address bit.

Write $z=t+\tfrac12\mathbf1$ for coordinates from the lower corner.
Before differencing and quantizing, we express $a+b^\top t$ as
$(a-\tfrac12\sum_i b_i)+b^\top z$. Set $u=h(1,z)/8$ and mask each $u_i$ by
$(u_i+(h-|r|)_+-h)_+$, using the stored tent value.
With the masked vector $m$, process the offset binary numerators
from least significant bit to most significant bit. For each bit
column $a$ use $v\gets(v+a^\top m)/2$ starting at zero. Subtract
$\sum_i m_i/2$ after the last column. For width $w_j=8+3(J-j)$
this leaves the signed dot product divided by $2^{w_j}$.
Accumulate one sixteenth of this result per record, double
$(d-2)j+3$ times at level end, then add to the output register.
The readout multiplies by 4096 and clips. Indeed the overall factor
on an unscaled numerator is
$4096\,h\,2^{(d-2)j+3}/(8\cdot16\cdot2^{w_j})=2^{-(3J-j)}$.

\paragraph{Word lengths and storage.}\label{app:shorttest}
The narrow network stores the sequence in one bias.
The wider network stores two symbols per weight. It has
32 columns and 33 or 63 rows in dimensions two or four.
Every second call advances the column pointer. At the
first column, load a row and pass its first word to the
decoder. At other columns shift one word out of the queue.
The prior word's last symbol is consumed on this same call.
The initial load costs one extra call. Both variants use
the scaled rank and tent gate above. The binary countdown
in the general proof serves arbitrary polynomial records.

Floor the encoded input to 32 fractional bits. This preserves
the first $3J+2\le11$ bits, including the convention at ties.
Replace $2^{-53}$ in the digit test by $2^{-32}$, generated
from $2^{-12}$ by two transfers with multiplier $2^{-10}$
during the initial load and decode. The 53 doublings still
saturate all positive tests. Accumulate half the signed dot
product instead of one sixteenth, and change the readout
from 4096 to 512. The local coordinate, scaling, bit scan
and accumulation together need at most
\[
 (3J+2-j)+dj+3+w_j+1
\]
fractional bits, at most 32 on these four grids.

In four dimensions the two blocks use $(q,r)=(54,243)$ and
$(183,436)$, respectively. The dense counts are 26,866 and
161,294. At 256 cells the long bias has 27,944 fractional
bits. The wider network uses $M=512$ and 25 bits per slot
including sign, ten integer bits and 14 fractional bits.
This costs about 4.03 million bits. With heterogeneous
word lengths the narrow network uses 511,577 bits:
14 sign and integer bits per slot, four fractional bits
for ordinary slots, 53 for the digit offset and 27,944
for the bias. These counts exclude format metadata.

Before clipping, both implementations agree with direct evaluation on 256 fits (16 and 64 cells in two dimensions, 16
and 256 in four). The 2,164,992 comparisons cover fresh inputs, lower
cell corners, diagonal neighbors ($\pm2^{-53}$ per coordinate, clamped
at zero) and the largest grid input. Batch evaluation reuses
input-independent rows and skips forced zeros. The short version uses
signed 64-bit integers with divisibility and range checks. For the first
fit at the larger sample size, three inputs per grid also pass through
every dense row.

\subsection{Adam under a common coefficient cap}\label{app:comparison}

\paragraph{Design and targets.}
Use four uniform inputs, noise level $\sigma=0.2$, coefficient bound
$M=8$ and output clipping at $\pm4$. Write $z=x-\tfrac12\mathbf1$.
The primary comparison uses the rotated quadratic at $B=256$ and $n=16384$.
Draw a uniformly random two-dimensional subspace per trial and set
$A=2P-I$ for its orthogonal projector $P$. The signal is $c z^\top A z$,
with $c>0$ chosen so that
\[
 c^2\left(\|A\|_F^2/72-\sum_i A_{ii}^2/120\right)=2/9 .
\]
The other signals are $\sqrt{2/3}\sum_i z_i$, the interaction in
Section~\ref{sec:moments} and
$\tfrac23\sum_{j=1}^2\sin(2\pi z_{2j-1})\sin(2\pi z_{2j})$.
All four signals have mean zero and variance $2/9$. Their smoothness
radii vary. For instance, each first partial derivative of the rotated
quadratic has Euclidean Lipschitz constant $2c$. Each of 32 independent
draws shares the design and noise across tasks, with nested sample sizes.
Select by mean squared loss on $n/2$ independent noisy validation pairs
and test against the regression function on 8192 fresh inputs.

\paragraph{Architecture and training.}
For $B=128,256,512$ use an eight-step loop of widths $(q,r)=(6,6),(8,11),(8,26)$,
respectively. Search untied depths $1,2,4,8$ at state widths $4$ and $q$,
taking the largest admissible positive hidden width for each shape.
Omit infeasible depths. The encoder starts with centered input coordinates
and $q-4$ random linear features of the centered inputs. Initialize
the additional encoder weights, readout weights, first residual weights
and first biases as independent centered Gaussian entries with standard
deviations $0.35,0.4,1/\sqrt q,0.15$, respectively. Set the residual
output weights and biases and the readout intercept to zero.
Pair the initial function across networks of the same state width.

Train all coefficients with Adam in single precision on common batches
of 128 sampled with replacement. Project onto $[-8,8]$ after each update.
Use initial rates $0.001$ and $0.003$, divided by ten after three quarters
of the updates. Save checkpoints at fractions
$(1,4,8,16,24,26,28,32)/32$ of the schedule, rounded down.
Select over both rates and all checkpoints and shapes within each family.
Recompute selected test predictions in double precision.

\paragraph{Counting work.}
We sum $q(5+2tr)$ forward multiply--accumulates per example at depth $t$
over all training batches and runs, including encoding and readout but
excluding validation, backpropagation and optimizer updates. With 2048
updates per loop run and $2163,2048,2058$ per untied run at the three
caps, untied work is $1.0004,1.0442,1.0001$ times loop work.
At $B=256$ the loop offers 16 validation candidates and the untied search 128.

\begin{table}[!htbp]\centering\small
\caption{Percentage change in mean test MSE relative to the untied search.
Negative values favor the loop.}
\label{tab:grid}
\setlength{\tabcolsep}{2.2pt}
\begin{tabular*}{\columnwidth}{@{\extracolsep{\fill}}rrrrrr@{}}\toprule
$n$ & Cap & Affine & \shortstack[r]{Rotated\\quadratic} & Interaction & Periodic\\\midrule
4096 & 128 & $+48^{*}$ & $-16$ & $+71$ & $+8$\\
4096 & 256 & $+48^{*}$ & $-36^{*}$ & $-33^{*}$ & $-20$\\
4096 & 512 & $+71^{*}$ & $-5$ & $-2$ & $-8$\\
16384 & 128 & $+68^{*}$ & $+7$ & $+57$ & $+9$\\
16384 & 256 & $+59^{*}$ & $-45^{*}$ & $-42^{*}$ & $-19$\\
16384 & 512 & $+32^{*}$ & $-15^{*}$ & $-12^{*}$ & $-18$\\
\bottomrule\end{tabular*}
\par\smallskip
\begin{minipage}{\columnwidth}\footnotesize\raggedright
$^{*}$ Two-sided paired $t$-test on 32 draws, $p<0.05/24$.
\end{minipage}
\end{table}

At $B=256$ and $n=16384$, Untied has lower error on 26 of 32 affine draws and
Loop on all 32 rotations (Table~\ref{tab:matched}). In the table's units, the mean
difference on rotations is $-1.10$ (pointwise 95\% interval $[-1.33,-0.88]$)
against the untied search and $+0.42$ ($[0.32,0.52]$) against untied copies.
At $B=128$, Loop has lower error on 28 rotations, but four errors above
$0.03$ reverse the mean ordering (Table~\ref{tab:grid}).

\needspace{8\baselineskip}
\paragraph{Longer training on new draws.}
The primary untied search selected width four and depths 1, 2 and 4
on 14, 12 and 6 draws, respectively. It selected the final checkpoint on 18 draws.
Table~\ref{tab:longrun} uses 32 fresh draws, rates $0.003$ and $0.01$
and 4096 updates for the loop and eight-shape search.
Matching the loop's 1448 forward operations per example gives each
shallow shape $\lceil4096\cdot1448/C\rceil$ updates, with
$C=220,212,180$, respectively. The loop and each shape offer 16
validation candidates apiece, the eight-shape search 128 and their
combined untied search 176. The inference-matched fit trains eight
independent copies of the same initial block on the loop schedule.

\begin{table}[!htbp]\centering\small
\caption{Rotated quadratic, 32 fresh draws at $n=16384$.
Test MSE is in units of $10^{-3}$, with loop mean $0.906$.
Work counts forward operations during training relative to the loop.
Wins count draws with lower loop error. Paired 95\% $t$ intervals
for loop minus untied are pointwise.}
\label{tab:longrun}
\setlength{\tabcolsep}{1.8pt}
\begin{tabular*}{\columnwidth}{@{\extracolsep{\fill}}lrrrrr@{}}\toprule
Untied fit & Slots & Work & MSE & Paired interval & Wins\\\midrule
Eight shapes & $\le256$ & 1.04 & 1.324 & $[-0.513,\, -0.324]$ & 30/32\\
One block & 254 & 1.00 & 1.063 & $[-0.251,\, -0.064]$ & 22/32\\
Two blocks & 249 & 1.00 & 1.097 & $[-0.262,\, -0.121]$ & 27/32\\
Four blocks & 221 & 1.00 & 1.225 & $[-0.404,\, -0.234]$ & 31/32\\
Combined search & $\le256$ & 4.04 & 1.018 & $[-0.194,\, -0.031]$ & 21/32\\
Untied copies & 1609 & 1.00 & 0.837 & $[0.016,\, 0.121]$ & 8/32\\
\bottomrule\end{tabular*}
\end{table}

\subsection{Gain of the explicit sign fit}\label{app:gainstudy}
Each of 24 independent draws uses $f(x)=\sqrt3\sum_{i=1}^4(x_i-1/2)$,
$\sigma=0.2$ and 16384 uniform training inputs. Fix the affine pilot,
residuals and 16384 fresh noiseless test inputs across $T=32,64,128,256,512$.
Fit signs and amplitude as in Appendix~\ref{app:gainproof}.
Regress gain and test MSE in units of $\sigma^2/n$ separately on
$K=T-\lceil\log_2 T\rceil$ with intercepts. Pointwise 95\% $t$ intervals for the mean slopes are
$[0.610,0.655]$ and $[0.612,0.656]$, respectively.

\needspace{8\baselineskip}

\subsection{Depth selection with Adam on a common signal}\label{app:window}
Both families admit the same one-block approximation to the interaction in
Section~\ref{sec:sweep} (Appendix~\ref{app:ridge-example}). We compare the fitted predictors as
the sample size and the selection rule vary.

We generate 128 independent draws per training size $N\in\{4096,16384\}$.
All fits in a draw share $N$ training observations, $N/2$ validation
observations and 8192 fresh inputs for noiseless testing.
Use the design, noise, initialization, clipping and batches of
Appendix~\ref{app:comparison}. With a cap of 640 coefficients, the loop uses
widths $(11,24)$, 630 coefficients and depths $1,2,4,\ldots,\sqrt N/2$.
For each untied depth $1,2,4,8$ and state width $4,11$, take the largest
admissible hidden width. Both searches share the one-step fit at width 11.

\paragraph{Fitting and selection.}
Run 2048 Adam updates per shape at each initial rate $0.00025,0.001,0.003$,
dividing the rate by ten after step 1536. Evaluate at steps
$64,256,512,1024,1536,1664,1792,2048$ using single-precision predictions
and double-precision loss accumulation. Minimize training loss over the 24
candidates per shape. The primary untied fit minimizes training loss over
the eight retained fits. The secondary rule uses validation on those fits.

\begin{table}[!htbp]\centering\small
\caption{Paired differences in test MSE times 1000 for
Table~\ref{tab:depth-example}. Each entry gives the mean difference
(first fit minus second) and its interval. Negative values favor the first fit.
The top three rows have nominal 95\% simultaneous coverage over six
comparisons. The last two rows give pointwise 95\% intervals.}
\label{tab:depth-paired}
\setlength{\tabcolsep}{4pt}
\begin{tabular*}{\linewidth}{@{\extracolsep{\fill}}lrlrl@{}}
\toprule
& \multicolumn{2}{c}{$N=4096$} & \multicolumn{2}{c}{$N=16384$}\\
\cmidrule(lr){2-3}\cmidrule(l){4-5}
First fit minus second & Mean & Interval & Mean & Interval\\
\midrule
Deepest loop $-$ untied (training) & $0.115$ & $[0.082,0.147]$ & $0.010$ & $[-0.004,0.024]$\\
Loop (training) $-$ untied (training) & $0.096$ & $[0.067,0.125]$ & $-0.024$ & $[-0.035,-0.012]$\\
Loop (validation) $-$ untied (training) & $-0.064$ & $[-0.093,-0.035]$ & $-0.034$ & $[-0.044,-0.025]$\\
\midrule
Loop (validation) $-$ loop (training) & $-0.160$ & $[-0.184,-0.136]$ & $-0.011$ & $[-0.016,-0.006]$\\
Loop (validation) $-$ untied (validation) & $0.044$ & $[0.023,0.065]$ & $-0.003$ & $[-0.009,0.004]$\\
\bottomrule
\end{tabular*}
\end{table}

\paragraph{Paired comparisons.}
For each size, the three prespecified contrasts in Table~\ref{tab:depth-paired}
have hypothesized signs $+,+,-$, in row order. We use paired $t_{127}$
intervals with quantile $1-0.05/12$ for these six contrasts and $0.975$
for the others. At $N=4096$ the three intervals lie on the predicted
sides of zero. At $N=16384$ the first spans zero and the second favors
the loop. The third favors Adaptive Loop at both sizes.

Validation reduces mean loop MSE by $9.0\%$ and $14.5\%$ relative to
Untied selected by training loss and by $19.9\%$ and $5.1\%$ relative
to depth selection by training loss. Median depth falls from 16 to 2
at the smaller size and stays at 4 at the larger. With validation in
both families, loop MSE is $7.3\%$ higher at the smaller size and the
paired interval includes zero at the larger.

\paragraph{Computation and optimization.}
At $q(5+2tr)$ forward multiply--accumulates per example for each shape,
the loop search uses $8.01$ and $16.09$ times the untied work. An
exploratory refit of the deepest loop's affine output by bounded least
squares before clipping lowers post-clipping training loss by more
than $\sigma^2/N$ on every draw. The median reductions, $7.4$ and $18.6$
in these units, give lower bounds on the median optimization gaps.
Selection uses the original fits.

\needspace{8\baselineskip}

\subsection{Depth selection at matched forward training work}\label{app:work}
With one start per shape, the deepest loops apply the block 32 or 64
times, making the loop search more expensive (Appendix~\ref{app:window}).
Additional untied starts match forward training work to within
$0.05\%$. Both families select by validation.

\paragraph{Paired design.}
At each training size we generate 1024 fresh independent draws using
the signal, noise, data splits, widths and depths of Appendix~\ref{app:window}.
On each draw all candidates share $N$ training observations, $N/2$
validation observations, 8192 fresh test inputs and a cap of 640 coefficients. Starts use independent initializations and minibatch sequences.
For a given start, all shapes share the minibatches and all networks
of the same state width share the initial prediction function.
The two searches share the first fit at width 11 and depth one.

\paragraph{Allocation.}
We count the forward multiply--accumulates of Appendix~\ref{app:window}
over all minibatches, learning rates, starts and shapes, charging the
common fit to both searches. The loop uses one start per depth.
For $N=4096$ and $16384$, respectively, each untied shape receives
8 and 16 starts, including its first. At each of the three initial learning
rates in Appendix~\ref{app:window}, the first start uses 2048 Adam updates. The remaining starts
use 2053 and 2061 updates, respectively, to match the forward counts.
We divide each rate by ten after three quarters of the updates
and save checkpoints at the fractions in Appendix~\ref{app:comparison},
rounding down to whole steps.

\paragraph{Selection and evaluation.}
For each shape we retain the fit with the smallest training MSE over
all starts, learning rates and checkpoints. Each family then selects
among its retained fits by validation MSE. Thus the extra starts
give the untied search more opportunities to minimize training loss
while keeping the number of untied validation candidates at eight.
Training ties favor earlier starts, smaller rates and earlier checkpoints,
in that order. Validation ties favor smaller depth, then smaller state width.
We fix both choices before evaluating squared error against the
regression function on the test inputs.

\begin{table}[!htbp]\centering\small
\caption{Test MSE times 1000 on 1024 paired draws per training size.
Differences use unrounded means (first minus second). SE is the paired
standard error. The top panel gives nominal 95\% simultaneous intervals
across sizes using the $0.9875$ quantile of $t_{1023}$. The lower panels
compare selection rules and starts on the same draws.}
\label{tab:matched-work}
\setlength{\tabcolsep}{3pt}
\begin{tabular*}{\linewidth}{@{\extracolsep{\fill}}rrrrrr@{}}
\toprule
Training size $N$ & First mean & Second mean & Difference & Paired SE & Interval\\
\midrule
\multicolumn{6}{@{}l}{\emph{Loop versus untied, both selected by validation}}\\
$4096$ & $0.6340$ & $0.6157$ & $0.0183$ & $0.0038$ & $[0.0097,0.0269]$\\
$16384$ & $0.2057$ & $0.1869$ & $0.0187$ & $0.0015$ & $[0.0155,0.0220]$\\
\addlinespace[4pt]
\multicolumn{6}{@{}l}{\emph{Untied with additional starts versus untied with one start}}\\
$4096$ & $0.6157$ & $0.5848$ & $0.0309$ & $0.0033$ & \textemdash\\
$16384$ & $0.1869$ & $0.2070$ & $-0.0201$ & $0.0014$ & \textemdash\\
\addlinespace[4pt]
\multicolumn{6}{@{}l}{\emph{Loop depth selected by validation versus training loss}}\\
$4096$ & $0.6340$ & $0.8064$ & $-0.1724$ & $0.0044$ & \textemdash\\
$16384$ & $0.2057$ & $0.2148$ & $-0.0092$ & $0.0010$ & \textemdash\\
\bottomrule
\end{tabular*}
\end{table}

\paragraph{Depth and architecture selection.}
Choosing depth by validation lowers loop MSE by $21.4\%$ at $N=4096$
and $4.3\%$ at $N=16384$ relative to choosing depth by training loss.
When both families use validation, loop MSE exceeds untied MSE by
$3.0\%$ and $10.0\%$, respectively. Both simultaneous intervals exclude
zero. At the smaller size, Untied has lower error with either allocation
of starts. Adding starts raises its error by $5.3\%$ there and lowers it
by $9.7\%$ at the larger size.

\paragraph{Comparison with Theorem~\ref{thm:selection}.}
The matched searches favor Untied at both sizes, whereas the asymptotic
ordering favors Adaptive Loop. At $\eta^2=\sqrt{v_n r_n}$ the ratios
$\eta^2/v_n$ and $r_n/\eta^2$ coincide, taking values $2.84$ and $3.76$
at the two sizes. Both ratios diverge in the theorem. The untied
approximation bound covers validation selection. For Loop, the theorem
requires sufficient width and training loss within $\kappa/N$ of the class
infimum at each depth. Here we select among Adam checkpoints at fixed widths.
The gap to the class infimum is unknown.

\paragraph{Computational cost.}
The untied-to-loop ratios for forward training work are $1.00041$ and
$1.00045$. Including backward matrix products, checkpoint scoring and
validation gives $0.984$ and $0.982$. The ratios for scalar parameter
updates are $10.24$ and $17.62$.

\needspace{8\baselineskip}

\subsection{Effect of the selection rule on risk ordering}\label{app:rules}
To isolate the effect of selection, we hold the trained networks in
Appendix~\ref{app:work} fixed on the same 1024 draws per size. This exploratory
comparison varies the rule for choosing loop depth and untied architecture.
Training loss selects among the fitted candidates here. In
Theorem~\ref{thm:selection}, the corresponding minimization for Untied ranges over
the full class up to the tolerance in~\eqref{pw:eq:mle}.

\begin{table}[!htbp]\centering\small
\caption{Mean test MSE times 1000 (standard error) on the draws in
Table~\ref{tab:matched-work}. The loop has one start per depth.
The full untied search uses 8 and 16 starts per shape, respectively.
The one-start rows restrict that search to its first start.}
\label{tab:app-rules}
\setlength{\tabcolsep}{3pt}
\begin{tabular*}{\linewidth}{@{\extracolsep{\fill}}lrr@{}}
\toprule
Fit and selection rule & $N=4096$ & $N=16384$\\
\midrule
Loop, depth by validation & $0.6340$ ($0.0038$) & $0.2057$ ($0.0013$)\\
Deepest loop & $0.8141$ ($0.0050$) & $0.2509$ ($0.0016$)\\
Loop, depth by training loss & $0.8064$ ($0.0050$) & $0.2148$ ($0.0014$)\\
\midrule
Untied, one start, shape by training loss & $0.7097$ ($0.0036$) & $0.2363$ ($0.0014$)\\
Untied, all starts, shape by training loss & $0.7589$ ($0.0037$) & $0.2361$ ($0.0013$)\\
Untied, one start, shape by validation & $0.5848$ ($0.0032$) & $0.2070$ ($0.0012$)\\
Untied, all starts, shape by validation & $0.6157$ ($0.0033$) & $0.1869$ ($0.0010$)\\
\bottomrule
\end{tabular*}
\end{table}

Changing the untied selection rule reverses the comparison with Adaptive
Loop at both sizes (Table~\ref{tab:app-rules}). With matched forward work, validation
in both families favors Untied. When training loss selects the untied
architecture, its mean test MSE lies between those of Adaptive Loop and
the deepest loop. Relative to this untied fit, Adaptive Loop lowers MSE by
$16.5\%$ and $12.9\%$, while the deepest loop raises it by $7.3\%$ and $6.3\%$.
Exploratory 95\% paired $t$ intervals for all four differences exclude
zero after Bonferroni adjustment for 24 contrasts (three loop rules, four untied
rules and two sizes). The same ordering holds with one untied start.

Choosing both depth and architecture by training loss favors Untied
at $N=4096$ and Loop at $N=16384$. Median depths under training and
validation selection are 16 and 2 at the smaller size and 4 and 4 at
the larger.

\end{document}